\documentclass[10pt,letterpaper]{article}

\usepackage[margin=1in]{geometry}
\usepackage[T1]{fontenc}
\usepackage{mathptmx}
\usepackage{microtype}
\usepackage{graphicx}
\usepackage{booktabs}
\usepackage[round,authoryear]{natbib}
\usepackage{amsmath}
\usepackage{amssymb}
\usepackage{mathtools}
\usepackage{amsthm}
\usepackage[font=small,labelfont=bf]{caption}
\usepackage{xcolor}
\usepackage{tikz}
\usepackage[hidelinks]{hyperref}
\usepackage[capitalize,noabbrev]{cleveref}
\usetikzlibrary{arrows.meta,positioning,fit,backgrounds,calc}

\theoremstyle{plain}
\newtheorem{theorem}{Theorem}[section]
\newtheorem{proposition}[theorem]{Proposition}

\theoremstyle{remark}

\newcommand{\ablMask}{52.45}

\newcommand{\ablUni}{49.82}
\newcommand{\ablUnshared}{55.45}
\newcommand{\ablUnsharedParams}{0.277}
\newcommand{\attnDistEnd}{15.5}
\newcommand{\attnDistStart}{14.5}
\newcommand{\cifarEpochs}{8}
\newcommand{\cifarMinutes}{10}
\newcommand{\ckaMask}{0.955}
\newcommand{\ckaNaive}{0.977}
\newcommand{\futureBwd}{0.91}
\newcommand{\futureFwd}{0.000}
\newcommand{\mainCifarOurs}{64.58}
\newcommand{\mainCifarVit}{67.33}
\newcommand{\mainFlops}{42}

\newcommand{\mnistEpochs}{4}
\newcommand{\oursCifarParams}{0.076}
\newcommand{\paramRatio}{3.6}
\newcommand{\readoutBwd}{60.30}
\newcommand{\readoutFwd}{52.70}
\newcommand{\readoutGap}{11.55}
\newcommand{\robustGapNoise}{4.20}
\newcommand{\scalingHalfGap}{21.3}
\newcommand{\tinyEpochs}{3}
\newcommand{\unsharedRatio}{3.6}
\newcommand{\vitCifarParams}{0.276}

\newcommand{\mainCifarSsm}{75.83}

\newcommand{\ablUniGap}{+2.63}
\newcommand{\ablNaiveGap}{+1.09}

\newcommand{\cifarGapVit}{2.75}
\newcommand{\cnnCifarParams}{0.134}
\newcommand{\ssmCifarParams}{0.383}
\newcommand{\robustDrop}{1.25}
\newcommand{\robustDropVit}{0.95}
\newcommand{\ablVitSmall}{45.71}
\newcommand{\ablVitSmallParams}{0.056}
\newcommand{\ablVitSmallGap}{6.74}
\newcommand{\ckaNaiveEnd}{0.90}
\newcommand{\readoutNaiveGap}{1.70}
\newcommand{\readoutNaiveFwd}{49.75}
\newcommand{\readoutMaskGapS}{6.20}
\newcommand{\readoutMaskFwdS}{47.65}
\newcommand{\readoutMaskBothS}{53.85}
\newcommand{\readoutNaiveBothS}{51.45}
\newcommand{\ckaMaskEnd}{0.895}
\newcommand{\ablKoneLoss}{0.84}

\newcommand{\ablAdjLoss}{1.30}
\newcommand{\ablKvLoss}{0.62}
\newcommand{\ablNoStepAbs}{0.69}
\newcommand{\ablLrLoss}{9.10}
\newcommand{\ablKthreeAbs}{0.04}
\newcommand{\robustOcc}{2.85}
\newcommand{\robustOccVit}{5.05}
\newcommand{\mainCifarCnn}{83.41}

\newcommand{\gridMinutes}{89}

\newcommand{\uwIdPsnr}{14.30}
\newcommand{\uwIdSsim}{0.4671}
\newcommand{\uwPsnrCnn}{19.88}
\newcommand{\uwSsimCnn}{0.7089}

\newcommand{\uwPsnrSsm}{18.81}

\newcommand{\uwPsnrVit}{19.66}

\newcommand{\uwPsnrBiloop}{19.39}

\newcommand{\uwGapVit}{0.27}
\newcommand{\uwGapCnn}{0.48}

\newcommand{\segDiceCnn}{0.757}
\newcommand{\segIouCnn}{0.652}

\newcommand{\segDiceSsm}{0.527}

\newcommand{\segParamSsm}{0.501}

\newcommand{\segDiceVit}{0.526}

\newcommand{\segParamVit}{0.357}

\newcommand{\segDiceBiloop}{0.548}

\newcommand{\segParamBiloop}{0.156}

\newcommand{\segDiceGapCnn}{0.208}

\newcommand{\medDermaCnn}{74.11}

\newcommand{\medDermaVit}{70.92}
\newcommand{\medDermaBiloop}{70.67}
\newcommand{\medBloodCnn}{94.53}

\newcommand{\medBloodBiloop}{86.00}

\newcommand{\txtCausalBpc}{1.569}
\newcommand{\txtCausalAcc}{53.0}
\newcommand{\txtLoopBpc}{1.645}
\newcommand{\txtLoopAcc}{51.2}
\newcommand{\txtLoopGap}{0.076}
\newcommand{\txtLoopGapPct}{4.8}
\newcommand{\txtParamCausal}{467}
\newcommand{\txtParamLoop}{169}
\newcommand{\txtParamRatioLoop}{2.8}
\newcommand{\txtMlmBpc}{2.041}
\newcommand{\txtMlmAcc}{42.5}
\newcommand{\txtParamMlm}{467}
\newcommand{\txtBiBpc}{1.445}
\newcommand{\txtBiAcc}{57.4}
\newcommand{\txtParamBi}{182}
\newcommand{\txtParamRatioMlm}{2.6}
\newcommand{\txtBiWinBits}{0.60}
\newcommand{\txtBiWinAcc}{14.9}
\newcommand{\txtAppAdv}{33}
\newcommand{\txtParamMlmDeep}{617}
\newcommand{\txtMlmDEightBpc}{3.00}
\newcommand{\txtMlmDEightBpcLr}{3.06}
\newcommand{\txtMlmDEightBpcLrLow}{3.07}
\newcommand{\txtMlmDEightAcc}{23.5}
\newcommand{\txtMlmRezeroBpc}{3.06}
\newcommand{\txtMlmRezeroAcc}{22.4}
\newcommand{\txtCausalRezeroBpc}{1.583}
\newcommand{\txtGateMaxMlmRezero}{0.08}
\newcommand{\txtGateMaxCausalRezero}{0.61}
\newcommand{\txtGateInitBpc}{3.70}
\newcommand{\txtMlmTenK}{1.623}
\newcommand{\txtMlmTenKAcc}{53.8}
\newcommand{\txtBiTenK}{1.249}
\newcommand{\txtBiTenKAcc}{64.2}
\newcommand{\txtTenKGap}{0.374}
\newcommand{\txtTenKGapAcc}{10.4}
\newcommand{\txtBiWinOverTenK}{0.179}
\newcommand{\txtSeedMlmMean}{2.32}
\newcommand{\txtSeedMlmSd}{0.63}
\newcommand{\txtSeedMlmLo}{1.87}
\newcommand{\txtSeedMlmHi}{3.04}
\newcommand{\txtSeedMlmAccMean}{37.2}
\newcommand{\txtSeedMlmAccSd}{12.0}
\newcommand{\txtSeedMlmCollapse}{3.04}
\newcommand{\txtSeedBiMean}{1.483}
\newcommand{\txtSeedBiSd}{0.034}
\newcommand{\txtSeedBiLo}{1.445}
\newcommand{\txtSeedBiHi}{1.506}
\newcommand{\txtSeedBiAccMean}{57.0}
\newcommand{\txtSeedBiAccSd}{0.4}
\newcommand{\txtReadFwdBpc}{1.545}
\newcommand{\txtReadFwdAcc}{54.7}
\newcommand{\txtReadBwdBpc}{1.509}
\newcommand{\txtReadBwdAcc}{55.9}
\newcommand{\txtReadFwdLoss}{0.101}
\newcommand{\txtReadBwdLoss}{0.064}

\newcommand{\ltThirtyBiloop}{76.11}
\newcommand{\ltThirtyVit}{79.03}
\newcommand{\ltThirtySsm}{84.43}
\newcommand{\ltThirtyCnn}{88.51}
\newcommand{\ltTenPBiloop}{55.10}
\newcommand{\ltTenPVit}{54.63}
\newcommand{\ltTenPSsm}{61.94}
\newcommand{\ltTenPCnn}{73.52}
\newcommand{\ltGainBiloop}{+11.5}

\newcommand{\ltGainVit}{+11.7}
\newcommand{\ltGapThirtyVit}{2.92}

\newcommand{\ltGainCnn}{+5.1}

\newcommand{\ltOnePLead}{0.67}

\newcommand{\ltTwoFivePLag}{0.85}
\newcommand{\ltTenPLead}{0.47}

\newcommand{\relNoiseOurs}{1.9}
\newcommand{\relOccOurs}{4.4}
\newcommand{\relNoiseVit}{1.4}
\newcommand{\relOccVit}{7.4}
\newcommand{\relNoiseSsm}{1.1}
\newcommand{\relOccSsm}{7.6}

\newcommand{\relOccCnn}{13.6}

\newcommand{\spanBpcOurs}{1.80}
\newcommand{\spanAccOurs}{49.1}
\newcommand{\spanBpcMlm}{3.10}
\newcommand{\spanAccMlm}{21.5}
\newcommand{\spanBpcGap}{1.31}
\newcommand{\spanAccGap}{27.5}
\newcommand{\spanParamOurs}{182}
\newcommand{\spanParamMlm}{467}
\newcommand{\infillSpaceTrainedOursThree}{32.0}

\newcommand{\infillOursThree}{37.0}
\newcommand{\infillExactOursThree}{10.9}
\newcommand{\infillOursFive}{24.9}

\newcommand{\infillOursNine}{20.5}

\newcommand{\infillSpaceTrainedMlmThree}{22.9}

\newcommand{\infillMlmThree}{10.2}
\newcommand{\infillExactMlmThree}{0.0}
\newcommand{\infillMlmFive}{9.9}

\newcommand{\infillMlmNine}{11.4}

\newcommand{\maeBandOurs}{11.81}
\newcommand{\maeBandVit}{11.85}
\newcommand{\maeBandFill}{7.15}

\newcommand{\maeBandSeedOurs}{11.81 and 11.79}
\newcommand{\maeBandSeedVit}{11.85 and 11.89}
\newcommand{\maeBandSeedGap}{0.04}
\newcommand{\maeSeedOurs}{14.27 and 14.29}
\newcommand{\maeSeedVit}{14.40 and 14.44}

\newcommand{\maeSeventyFiveOurs}{12.02}
\newcommand{\maeSeventyFiveVit}{12.20}

\newcommand{\spanFiveBpcOurs}{2.13}
\newcommand{\spanFiveAccOurs}{41.8}
\newcommand{\spanFiveBpcMlm}{3.09}

\newcommand{\spanFiveGap}{0.96}
\newcommand{\spanFiveSeedOurs}{2.13 and 2.12}
\newcommand{\spanFiveSeedMlm}{3.09 and 3.10}
\newcommand{\spanNineBpcOurs}{2.46}
\newcommand{\spanNineAccOurs}{34.6}
\newcommand{\spanNineBpcMlm}{3.07}

\newcommand{\spanNineGap}{0.61}
\newcommand{\spanLrControl}{3.11}
\newcommand{\spanSeedsMlm}{3.10, 3.09, 2.60}
\newcommand{\spanSeedsOurs}{1.80 and 1.83}
\newcommand{\spanBestMlmGap}{0.80}
\newcommand{\spanSdMlm}{0.29}
\newcommand{\spanSdOurs}{0.02}
\newcommand{\maePsnrOurs}{14.27}
\newcommand{\maePsnrFill}{7.13}
\newcommand{\maeParamOurs}{99}
\newcommand{\maePsnrVit}{14.40}
\newcommand{\maeParamVit}{290}
\newcommand{\maeGap}{-0.13}
\newcommand{\spanReadFwd}{1.91}
\newcommand{\spanReadFwdAcc}{45.9}
\newcommand{\spanReadBwd}{1.81}
\newcommand{\spanReadBwdAcc}{47.7}
\newcommand{\bandReadFwd}{11.75}
\newcommand{\bandReadBwd}{11.80}
\newcommand{\maeBandFourOurs}{9.62}
\newcommand{\maeBandFourVit}{9.78}
\newcommand{\maeTwentyOurs}{14.71}
\newcommand{\maeTwentyVit}{14.85}

\title{\bf BiLoopFormer: Reusing a Shared Transformer Stack\\ Forward and Backward for Vision}
\author{Zhuoran Zheng\\ \small Independent Researcher}
\date{}

\begin{document}
\maketitle

\begin{abstract}\noindent
Looped transformers reuse one block across depth, but they still traverse it in one
direction. Making such a model bidirectional is harder than it looks: reversing the
token order between passes, the way a bi-LSTM does, is close to a no-op, because
self-attention is permutation-equivariant and both passes then compute the same
function. What breaks the symmetry is masking. We run the shared stack forward under a
prefix mask and backward, in reverse block order, under a suffix mask, so that every
token receives a prefix summary and a suffix summary, and concatenate the two pooled
states in a bi-LSTM read-out. At matched FLOPs this model carries $3.6\times$ fewer
parameters than a ViT and reaches \mainCifarOurs\% on CIFAR-10, against
\mainCifarVit\% for the ViT and \mainCifarCnn\% for a compute-matched ResNet. The
masked second sweep is worth \ablUniGap\ points over unidirectional looping, while
transposed weights and swapped query/value roles both fall short of plain weight tying.
On a synthetic underwater-restoration probe it lands within
0.5\,dB of a compute-matched UNet; on polyp segmentation and two MedMNIST datasets the
same pattern holds, with BLF the most parameter-efficient encoder and never the most
accurate. On character-level language modelling a looped causal transformer gives up
\txtLoopGap{} bits per character for \txtParamRatioLoop$\times$ fewer parameters, the same
trade as in vision; on masked infilling the same mechanism is the one place where the
second direction wins, ahead of a full-attention model with \txtParamRatioMlm$\times$ its
parameters, by a margin that survives three seeds and widens when the budget doubles. The
advantage is task-shaped: it appears where a contiguous gap has to be resolved into discrete
symbols, and it vanishes, without ever becoming a penalty, where the gap is pixels. We make no claim of state-of-the-art accuracy: at
this compute scale the convolutional prior still wins on every dataset, and what
bidirectionality buys is parameter efficiency rather than accuracy. The contribution is
a cheap way to give a looped transformer two directions, plus an explanation of why the
obvious version of it fails.
\end{abstract}

\section{Introduction}
\label{sec:intro}

A bidirectional LSTM reads a sequence twice with the same weights: left-to-right and
right-to-left, and concatenates the two hidden states. Two properties make this
attractive: the parameter count does not grow with the number of passes, and the two
directions are genuinely complementary, since a causal recurrence can only aggregate a
prefix while an anti-causal one can only aggregate a suffix.

Transformers abandoned both properties. A $D$-layer ViT allocates a fresh parameter
block to every layer and every token attends to every other token, so depth buys
expressive power at a linear cost in parameters, and the notion of a ``direction''
disappears. Recurrent-depth or looped transformers
\citep{dehghani2019universal,lan2020albert,bai2019deq,geiping2025recurrent} restore
parameter sharing by applying one stack repeatedly, but they keep a single traversal
order. One might try to bolt on bidirectionality by reversing the token sequence
between passes, which is exactly what a bi-LSTM does. We show in
\Cref{sec:why-mask} that for a transformer this is nearly vacuous: self-attention is
permutation-equivariant, so flipping the tokens, applying the block and flipping back
returns the same function. Reversal only changes the composition order of the blocks,
which is a weak perturbation, and our measurements confirm that such a ``naive
backward'' pass is highly redundant with the forward one.

The fix we propose is to make the two sweeps \emph{directionally masked}. The forward
sweep uses a prefix mask (token $i$ only sees $j\le i$), the backward sweep uses a
suffix mask (token $i$ only sees $j\ge i$) while running the blocks in reverse order.
The sweeps now compute provably different functions whose supports are complementary,
so the concatenated read-out sees, for every token, both a prefix summary produced in
the forward pass and a suffix summary produced in the backward pass. Because the blocks
are shared, the parameter count stays at that of a shallow transformer while the
compute is that of a deep one.

We call the resulting model \emph{BiLoopFormer} (BLF). A cycle consists of one forward
and one backward sweep; $K$ cycles are run; the only per-application parameters are
small step embeddings plus ReZero-style residual gates, which let one shared block
behave differently at different positions of the unrolled computation.

We evaluate BLF at a fixed compute budget rather than at the scale of modern vision
benchmarks: the question ``does the bidirectional reuse pay for itself?'' is only
answerable when every family gets the same FLOPs, the same tokenisation, the same
augmentation, the same optimiser and the same number of epochs. Concretely:
\begin{itemize}
\item We analyse why naive token reversal is redundant in transformers and identify
directional masking as the ingredient that makes a bi-LSTM-style second pass
informative (\Cref{sec:why-mask}, \Cref{sec:analysis}).
\item We introduce BLF, a bidirectional recurrent-depth transformer whose read-out
mirrors a bi-LSTM (\Cref{sec:method}), and run a matched-compute study on MNIST,
CIFAR-10 and Tiny-ImageNet against ViT, ResNet and an SSM at
\paramRatio$\times$ fewer parameters than the ViT (\Cref{sec:main}). We report both
what the design buys (parameter efficiency, a \ablUniGap-point gain over
unidirectional looping at equal compute) and what it does not (absolute accuracy
against a compute-matched ResNet at 50k training images).
\item We carry the same comparison into three settings the classifier does not cover:
synthetic underwater restoration (\Cref{sec:uw}), polyp segmentation
(\Cref{sec:seg}) and two MedMNIST datasets (\Cref{sec:med}). None of them changes the
verdict; together they show where the parameter saving is worth paying for.
\item We dissect where the gain comes from: loop count, direction, weight sharing,
step embeddings and mask granularity (\Cref{sec:abl}); representation drift across
sweeps via CKA, attention entropy, distance and future-mass statistics, and a direct
read-out ablation (\Cref{sec:analysis}); test-time loop scaling
(\Cref{sec:scaling}) and robustness (\Cref{sec:robust}).
\end{itemize}

\paragraph{What kind of paper this is.} BLF is not proposed as a state-of-the-art
vision model, and none of our tables should be read that way. It is a low-parameter
architecture with a mechanism we can state and test: one block, two masked directions,
a read-out that mirrors a bi-LSTM. At a fixed 40-MFLOP budget the design lands
\paramRatio$\times$ below a ViT in parameters and below it in accuracy, which is the
trade we set out to measure rather than a result we set out to win. What we claim is
that the trade is real, that its size is measurable, and that the obvious alternative
--- reversing tokens --- provably does not achieve it. We are equally explicit about
the limits of the evidence: the study is CPU-scale, single-seed for the largest grid
points, and short-schedule. \Cref{sec:limits} lists what we believe does and does not
follow.

\section{Related Work}
\label{sec:related}

\paragraph{Bidirectional sequence models.}
The bi-LSTM \citep{graves2005framewise} runs a forward and a backward LSTM over the same
input and concatenates their outputs; the construction underlies most pre-transformer
sequence labelling systems. Its key property is that the two directions share an
architecture but not a direction of information flow, which makes their outputs
complementary rather than duplicate. BLF imports this idea into a transformer stack
while sharing weights across directions as well as across depth.

\paragraph{Recurrent depth and looped transformers.}
The Universal Transformer \citep{dehghani2019universal} applies one block repeatedly
with per-step embeddings; ALBERT \citep{lan2020albert} shares parameters across layers
of a language model; deep equilibrium models \citep{bai2019deq} solve for a fixed point
instead of unrolling; and recent work scales test-time compute with latent recurrent
depth \citep{geiping2025recurrent}. Looped transformers have also been analysed as
programmable computers \citep{giannou2023looped}. All of these reuse weights across a
single traversal direction. BLF adds a second, directionally masked traversal and a
two-branch read-out, and treats the number of loops as an inference-time knob.

\paragraph{Efficient vision transformers.}
ViT \citep{dosovitskiy2021vit}, DeiT \citep{touvron2021deit}, Swin
\citep{liu2021swin}, MLP-Mixer \citep{tolstikhin2021mixer} and ConvNeXt
\citep{liu2022convnext} trade accuracy against compute in different ways. Our baselines
are deliberately the plainest members of each family, sized to a common FLOP budget,
because the claim under test is about weight reuse rather than about any particular
architectural refinement.

\paragraph{State-space and selective sequence models.}
S4 \citep{gu2021s4} and Mamba \citep{gu2023mamba} replace attention with a linear-time
recurrence whose parameters do not depend on sequence length; vision variants scan
images along multiple directions \citep{zhu2024vim,liu2024vmamba}. Bidirectional
scanning is standard there, which makes an SSM the natural strong baseline for a model
that also claims bidirectionality.

\paragraph{Representation similarity.}
CKA \citep{kornblith2019cka} measures the similarity of two representation matrices up
to orthogonal transform and is widely used to compare layers and models; we use it to
quantify how far the backward sweep drifts from the forward one.

\section{Method}
\label{sec:method}

\subsection{Tokenisation and the shared block}
An image $x\in\mathbb{R}^{C\times H\times W}$ is split into $L=(H/p)(W/p)$ patches, each
linearly projected to dimension $d$ and summed with a learned positional embedding,
giving $X^{(0)}\in\mathbb{R}^{L\times d}$. The only computational primitive is a
pre-LayerNorm transformer block
\begin{equation}
\begin{aligned}
B(X)={}&X+\alpha_a\,\mathrm{MHSA}\big(\mathrm{LN}(X)+s,\,M\big)\\
&+ \alpha_m\,\mathrm{MLP}\big(\mathrm{LN}(X')\big),
\end{aligned}
\label{eq:block}
\end{equation}
where $s\in\mathbb{R}^{d}$ is a step embedding (added before normalisation), $M$ is the
attention mask, and $\alpha_a,\alpha_m$ are ReZero-style scalars initialised at zero
\citep{bachlechner2021rezero} so that every block starts as the identity and the
unrolled computation trains stably. We use $N$ such blocks, shared across all
applications, so $|\theta|$ does not grow with the number of passes.

\subsection{Directional sweeps}
\label{sec:directional}
A sweep is a sequence of applications of the shared blocks to the token matrix. In the
\emph{forward} sweep the blocks are applied in order $B_1,\dots,B_N$ and attention uses
a prefix mask
\begin{equation}
M^{f}_{ij}=1 \iff j\le i ,
\end{equation}
so that token $i$ aggregates information from the prefix $\{1,\dots,i\}$ only. In the
\emph{backward} sweep the blocks are applied in the reverse order $B_N,\dots,B_1$ to the
state produced by the forward sweep, and attention uses the suffix mask
\begin{equation}
M^{b}_{ij}=1 \iff j\ge i ,
\end{equation}
so that token $i$ aggregates the suffix $\{i,\dots,L\}$. Because the backward sweep is
initialised from the forward state, a token that has already absorbed its prefix in the
forward pass now absorbs its suffix on top of it: at the end of a cycle the state of
token $i$ is informed by the entire image, but the two halves of the evidence arrive
through two different, weight-shared computations. The read-out keeps both,
\begin{equation}
z=\big[\,\tfrac{1}{L}\textstyle\sum_i \mathrm{LN}(X^{(K)}_i)\;;\;\tfrac{1}{L}\sum_i \mathrm{LN}(Y^{(K)}_i)\,\big]\in\mathbb{R}^{2d},
\label{eq:readout}
\end{equation}
exactly as a bi-LSTM concatenates its two directions. A cycle is one forward plus one
backward sweep; $K$ cycles are run, with $X^{(k+1)}$ initialised from $Y^{(k)}$.

\subsection{Which operator runs the backward sweep?}
\label{sec:backop}
Masks alone do not decide what the second pass computes; we therefore treat the
\emph{operator} of the backward sweep as a design axis. All options below reuse the same
parameters, so they are indistinguishable in the parameter and FLOP budget and can be
compared directly.

\emph{(i) Tied.} The backward sweep applies $B_N,\dots,B_1$ with the same weights and the
suffix mask. This is the default and the variant used in all main experiments.

\emph{(ii) Reversal.} Flip the token axis and run the blocks in their original order;
this is what a bi-LSTM would suggest and, as \Cref{prop:perm} shows, it is a no-op for an
unmasked transformer.

\emph{(iii) Transposed (adjoint-like).} Replace every linear map $W$ of the block by
$W^\top$ and run the MLP in reverse order, i.e.\ the backward sweep computes
\begin{equation}
\begin{aligned}
&Y \;=\; \big(B_1^{\scalebox{0.9}{$\top$}}\circ\cdots\circ B_N^{\scalebox{0.9}{$\top$}}\big)(X),\\
&B^{\scalebox{0.9}{$\top$}}(x)=x+g_2\,\mathrm{MLP}^{\scalebox{0.9}{$\top$}}\big(x+g_1\,\mathrm{Att}^{\scalebox{0.9}{$\top$}}(x)\big),
\end{aligned}
\end{equation}
where $\mathrm{Att}^{\top}$ uses $Q=xW_Q^\top$, $K=xW_K^\top$, $V=xW_V^\top$ and projects
with $W_O$ instead of $W_O^\top$. For the linear part this is exactly the adjoint of the
forward map, so the pair $(B,B^{\top})$ behaves like a forward/adjoint pair in
forward--backward inference or loopy belief propagation, and because $W^\top W\neq I$ the
composition is \emph{not} the identity even without any mask. This variant is the
cheapest way to give the second sweep a genuinely different function while keeping
weight sharing.

\emph{(iv) Q/V swap.} Keep all weights and swap the roles of query and value,
$Q=xW_V^\top$, $V=xW_Q^\top$, so that in the backward sweep information is routed by the
value subspace and gated by the query subspace. The attention matrix is of the same
functional form but reads a different geometry of the token set.

One further option is to transpose the attention matrix itself, $A\mapsto A^\top$. With a
shared $Q/K$ map this is algebraically the suffix-mask variant with swapped summation
order, so it is a re-parameterisation of (i) rather than an independent design and we do
not report it separately. Options (iii) and (iv) are evaluated in \Cref{tab:abl}.

\subsection{Where the parameters go}
The parameter count is
\begin{equation}
|\theta| \;=\; \underbrace{N\,|B|}_{\text{shared blocks}} \;+\; \underbrace{2NK\,d}_{\text{step embeddings}} \;+\; \underbrace{2d\,|\mathcal{Y}|}_{\text{read-out}},
\end{equation}
while the compute of one forward pass is
$\mathrm{FLOPs}=2NK\cdot \mathrm{FLOPs}(B)$.
An unshared transformer with the same compute needs $2NK$ blocks and therefore
$2K$ times more block parameters. Step embeddings are the only thing that tells the
shared block \emph{where} in the unrolled computation it is; they cost $O(NKd)$ and are
ablated in \Cref{sec:abl}.

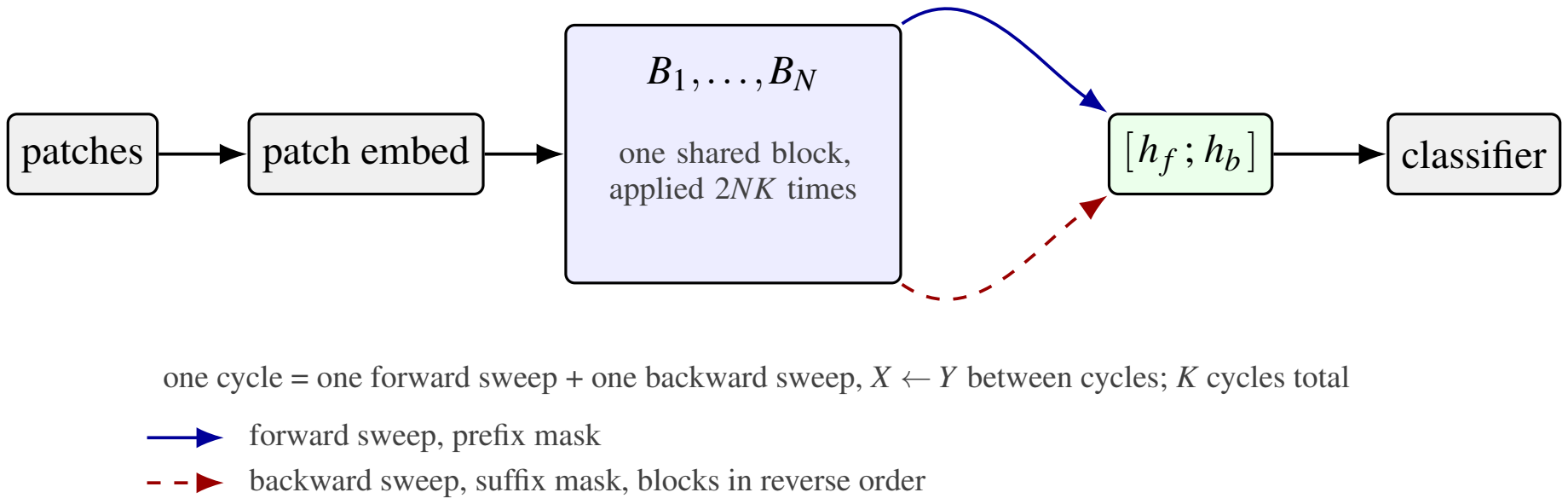
\begin{figure}[t]
\centering
\begin{tikzpicture}[font=\small,>=Latex,x=1cm,y=1cm,
  box/.style={draw,rounded corners=2pt,minimum height=0.62cm,align=center,
              inner sep=3pt,line width=0.6pt},
  lab/.style={font=\scriptsize,text=black!75},
  ar/.style={->,line width=0.7pt}]

\node[box,fill=black!6] (img)   at (0.55,0)   {patches};
\node[box,fill=black!6] (emb)   at (2.75,0)   {patch embed};
\node[box,fill=blue!7,minimum height=2.0cm,minimum width=2.6cm] (stk) at (5.6,0) {};
\node[font=\small] at (5.6,0.62) {$B_1,\dots,B_N$};
\node[lab,align=center,text width=2.35cm] at (5.6,-0.15)
     {one shared block,\\ applied $2NK$ times};
\node[box,fill=green!8] (ro) at (9.15,0) {$[\,h_f\,;\,h_b\,]$};
\node[box,fill=black!6] (cls) at (11.35,0) {classifier};

\draw[ar] (img.east) -- (emb.west);
\draw[ar] (emb.east) -- (stk.west);
\draw[ar] (ro.east) -- (cls.west);

% two sweeps across the stack
\draw[ar,blue!60!black] (stk.north east) to[out=35,in=145] (ro.north west);
\draw[ar,red!60!black,dashed] (stk.south east) to[out=-35,in=-145] (ro.south west);

% legend
\node[lab,anchor=west] at (1.05,-1.75) {one cycle = one forward sweep + one backward sweep,
$X\leftarrow Y$ between cycles; $K$ cycles total};
\draw[blue!60!black,line width=0.7pt,->] (1.05,-2.2) -- (1.65,-2.2);
\node[lab,anchor=west] at (1.72,-2.2) {forward sweep, prefix mask};
\draw[red!60!black,line width=0.7pt,dashed,->] (1.05,-2.55) -- (1.65,-2.55);
\node[lab,anchor=west] at (1.72,-2.55) {backward sweep, suffix mask, blocks in reverse order};
\end{tikzpicture}
\caption{BiLoopFormer. One shared stack is applied $2NK$ times: a forward sweep under a
prefix mask, then a backward sweep under a suffix mask with the blocks in reverse order.
The two sweeps are chained ($X\leftarrow Y$) into $K$ cycles, and the read-out
concatenates the pooled forward and backward states as in a bi-LSTM.}
\label{fig:arch}
\end{figure}

\subsection{Why the naive backward pass is (almost) a no-op}
\label{sec:why-mask}

The natural first attempt is to do what a bi-LSTM does to a transformer: flip the token
order between the two passes. The following observation explains why this
under-delivers.

\begin{proposition}[Reversal redundancy]
\label{prop:perm}
Let $P$ be the token-reversal permutation and let every block $B_i$ be
permutation-equivariant, i.e.\ $B_i(PX)=P\,B_i(X)$. Then for any composition
$F=B_{i_1}\circ\dots\circ B_{i_m}$,
\begin{equation}
\begin{aligned}
P^{-1}F(PX) &\;=\; (P^{-1}B_{i_1}P)\circ\dots\circ(P^{-1}B_{i_m}P)(X)\\
&\;=\; B_{i_1}\circ\dots\circ B_{i_m}(X)=F(X).
\end{aligned}
\end{equation}
Hence flipping the tokens, applying the stack and flipping back returns the same
function as applying the stack without any flipping.
\end{proposition}

\begin{proof}[Proof sketch]
Self-attention computes $\mathrm{softmax}(QK^\top/\sqrt{d_h})V$; conjugating by $P$
permutes both rows and columns of the attention matrix and the rows of $V$, which
leaves the result equal to $P\,\mathrm{Attn}(X)$. LayerNorm, MLPs, the residual adds and
the step embedding act token-wise, hence commute with $P$ in the same way. The identity
follows by induction over the composition.
\end{proof}

Proposition~\ref{prop:perm} says that in an unmasked transformer the only effect of a
reversed sweep is to change the \emph{order} in which the same blocks are composed
($B_N\circ\dots\circ B_1$ versus $B_1\circ\dots\circ B_N$); the token reversal itself
contributes nothing. Order reversal is a weak perturbation of the function class, and the measurements
agree: the naive reversal recovers only \ablNaiveGap\ of the \ablUniGap\ points
that masking buys over unidirectional looping (\Cref{sec:abl}), its second branch
contributes \readoutNaiveGap\ points in the read-out ablation against
\readoutMaskGapS\ for the masked one (\Cref{sec:analysis}), and CKA between the
turning-point states is \ckaNaive\ against \ckaMask.
Directional masking breaks the symmetry at its root: with $M^f$ the output at token $i$
depends only on $\{j\le i\}$, with $M^b$ only on $\{j\ge i\}$. For any $i$ that is
neither the first nor the last token the two supports differ, and no permutation can
map one function onto the other. The two sweeps are therefore genuinely complementary,
which is the property we want to buy with the second pass.

\begin{figure}[t]
\centering
\begin{minipage}{\linewidth}
\vspace{2pt}
\rule{\linewidth}{0.6pt}
\noindent\textbf{Algorithm 1} BiLoopFormer forward pass
\vspace{2pt}\\
\rule{\linewidth}{0.4pt}
\begin{enumerate}\itemsep0pt\parskip0pt\topsep2pt
\item $X\gets \mathrm{PatchEmbed}(x)+P$
\item \textbf{for} $k=1$ \textbf{to} $K$ \textbf{do}
\item \hspace{1em}\textbf{for} $i=1$ \textbf{to} $N$ \textbf{do} \hfill\emph{forward sweep, prefix mask}
\item \hspace{2em}$X \gets B_i\big(X+s_{k,i,f},\,M^{f}\big)$
\item \hspace{1em}\textbf{end for}; \ $Y\gets X$
\item \hspace{1em}\textbf{for} $i=N$ \textbf{to} $1$ \textbf{do} \hfill\emph{backward sweep, suffix mask}
\item \hspace{2em}$Y \gets B_i\big(Y+s_{k,i,b},\,M^{b}\big)$
\item \hspace{1em}\textbf{end for}; \ $X\gets Y$ \hfill\emph{hand-off to the next cycle}
\item \textbf{end for}
\item $z\gets[\mathrm{pool}(\mathrm{LN}(X));\mathrm{pool}(\mathrm{LN}(Y))]$; \ \textbf{return} $\mathrm{softmax}(Wz+b)$
\end{enumerate}
\vspace{1pt}
\rule{\linewidth}{0.6pt}
\end{minipage}
\caption{BLF unrolls two directionally masked sweeps per cycle; the blocks $B_i$, the
step embeddings $s$ and the mask pattern $M^{f}/M^{b}$ are the only ingredients.}
\label{alg:blf}
\end{figure}

\subsection{Instantiation and cost}
We use $d=64$, $N=2$ shared blocks, $K=2$ cycles and 4 heads, which gives $2NK=8$
block applications, i.e.\ the same block-level compute as an 8-layer ViT. The model has
\oursCifarParams\,M parameters versus \vitCifarParams\,M for the compute-matched ViT.
$K$ is a free variable at inference time (\Cref{sec:scaling}): because the step
embeddings are indexed by application, a model trained with $K=2$ can be evaluated with
$K=1$ (half the compute) or $K=3,4$ (more compute, embeddings recycled).

\section{Experiments}
\label{sec:exp}

\subsection{Protocol}
\label{sec:protocol}
\paragraph{Data.} MNIST \citep{lecun1998mnist} ($28\times28$, 60k/10k),
CIFAR-10 \citep{krizhevsky2009cifar} ($32\times32$, 50k/10k) and Tiny-ImageNet
($64\times64$, 200 classes; we train on a 50k subset, 100 images per class, to fit the
CPU budget). Patches are $4\times4$ for MNIST/CIFAR ($L=49$/$64$) and $8\times8$ for
Tiny-ImageNet ($L=64$).

\paragraph{Matched compute.} Every family is sized to the FLOP budget of an 8-layer
ViT at width 64: \mainFlops\,MFLOPs per image on CIFAR-10 (\Cref{tab:main} reports the
exact figure for every entry). ResNet and the SSM are re-sized by a search over widths /
depths / state size so that their profiler-counted FLOPs land within a few percent of
this budget. The SSM baseline is the diagonal (S4D) variant; see \Cref{app:impl} for why a
selective (S6) scan is out of reach at this compute scale. Both sequence baselines are
unidirectional, the standard setting for a vision classifier.

\paragraph{Training.} All models share one recipe: AdamW \citep{loshchilov2019adamw},
learning rate $3\times10^{-3}$, weight decay $0.05$, cosine schedule with one warm-up
epoch, batch size 128, label smoothing 0.1, gradient clipping 1.0, random crop with
reflect padding and horizontal flips for the image datasets, no augmentation for
MNIST. CIFAR-10 runs for \cifarEpochs\ epochs, MNIST \mnistEpochs, Tiny-ImageNet
\tinyEpochs. Everything runs on 4 CPU cores; a CIFAR-10 run takes
$\approx$\cifarMinutes\,min. Each run uses one fixed seed; grid points are single-seed
and we report the final-epoch value, with the caveat recorded in
\Cref{sec:limits}.

\subsection{Main results}
\label{sec:main}
\begin{table}[t]
\caption{Test accuracy under a matched-compute budget on three datasets ($\approx$42 MFLOPs per image on CIFAR-10). Parameters and FLOPs are reported for the CIFAR-10 instantiation; all families share the same patch embedding and training recipe.}
\label{tab:main}
\centering\footnotesize\setlength{\tabcolsep}{2pt}
\begin{tabular}{lccc cc}
\toprule
Model & MNIST & CIFAR & Tiny-IN & Par. (M) & MFLOPs \\
\midrule
ViT (compute-matched) & 93.82 & 67.33 & 10.32 & 0.276 & 42.5 \\
BLF (ours) & 90.72 & 64.58 & 9.42 & 0.076 & 42.4 \\
SSM (S4D) & 97.91 & 75.83 & 14.40 & 0.383 & 43.5 \\
ResNet & 98.18 & 83.41 & 15.97 & 0.134 & 41.0 \\
\bottomrule
\end{tabular}
\end{table}

\Cref{tab:main} reports test accuracy at matched compute. The result is not the one we
hoped for, and we state it plainly: \emph{the compute-matched ResNet is the strongest
model at this scale}, and among the sequence models the SSM is second. On CIFAR-10 BLF
reaches \mainCifarOurs\% against \mainCifarVit\% for the ViT, a gap of \cifarGapVit\
points, and it trails the SSM on MNIST as well, while using \paramRatio$\times$ fewer
parameters than the ViT. Three observations follow.

\emph{(i) Convolutional priors dominate a 40-MFLOP budget.} The ResNet reaches
\mainCifarCnn\% on CIFAR-10 against \mainCifarVit\% for the ViT. At 50k training images
and eight epochs, a 0.13M-parameter convnet with the right inductive bias is simply a
better use of 41 MFLOPs than any of the token-mixing alternatives. This is a
scale statement, not a verdict on architecture: the same ViT is still behind the ResNet
at 30 epochs (\Cref{sec:budget}), and the crossover reported in the literature needs both
more data and more epochs than our CPU budget allows (\Cref{sec:limits}).

\emph{(ii) BLF buys parameters, not points.} BLF reaches \mainCifarOurs\% with
\oursCifarParams\,M parameters against \mainCifarVit\% with \vitCifarParams\,M for the
ViT: \paramRatio$\times$ fewer parameters for about three points of accuracy. The
trade is the expected one for recurrent depth --- a shared block applied eight times
has a quarter of the degrees of freedom of eight independent blocks --- and the
ablation in \Cref{sec:abl} measures it directly: unsharing the same architecture
recovers those points and multiplies parameters by \unsharedRatio.

\emph{(iii) The bidirectional pass is what keeps BLF competitive at all.} Without it
(Eight forward applications, same compute) the same model loses \ablUniGap\ points on
CIFAR-10, and the gap to the ViT roughly doubles. Whatever accuracy BLF has is
carried by the second, masked sweep; the looped stack alone is not enough.

\begin{figure}[t]
\centering
\includegraphics[width=\linewidth]{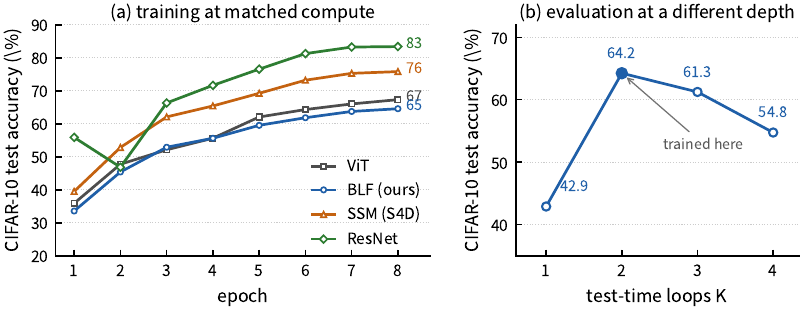}
\caption{(a) Test accuracy per epoch on CIFAR-10 at matched compute. (b) The model
trained with $K=2$ evaluated at other loop counts; each point is annotated with its
accuracy and $K$ is the number of forward--backward cycles, i.e.\ $4K$ block
applications.}
\label{fig:dyn}
\end{figure}

\Cref{fig:dyn}(a) shows the learning curves. BLF is not a late bloomer: at 30 epochs, on
the same protocol, it gains \ltGainBiloop{} points and the ViT gains \ltGainVit{}, so the
gap stays where it was (\Cref{sec:budget}). The signature is that of a model whose
effective capacity, not its optimisation, is the binding constraint.

\subsection{Training budget and label scarcity}
\label{sec:budget}
\begin{table}[t]
\centering\small
\caption{CIFAR-10 at three budgets. Every row keeps the $\approx$42.5\,MFLOPs forward pass
of Table~\ref{tab:main}; only the number of epochs and the size of the training set change.
All runs are single-seed. The last column uses 5000 of the 50000 training images and
40 epochs, so its absolute numbers are not comparable with the two columns before it.}
\label{tab:budget}
\begin{tabular}{lcccccc}
\toprule
 & & & \multicolumn{2}{c}{full training set} & \multicolumn{1}{c}{10\% labels} \\
\cmidrule(lr){4-5}
Model & Params (M) & MFLOPs & 8 ep & 30 ep & 40 ep \\
\midrule
BLF (ours) & \oursCifarParams & 42.4 & \mainCifarOurs & \ltThirtyBiloop & \ltTenPBiloop \\
ViT & \vitCifarParams & 42.5 & \mainCifarVit & \ltThirtyVit & \ltTenPVit \\
SSM (S4D) & \ssmCifarParams & 38.7 & \mainCifarSsm & \ltThirtySsm & \ltTenPSsm \\
ResNet & \cnnCifarParams & 41.0 & \mainCifarCnn & \ltThirtyCnn & \ltTenPCnn \\
\bottomrule
\end{tabular}
\end{table}

Three things could explain the deficit of \Cref{tab:main}: too few epochs, too few
parameters, or the wrong task regime. The first is testable inside our CPU budget and
turns out to be irrelevant; the third turns out to be where the architecture earns its
parameters back.

\begin{figure}[t]
\centering
\includegraphics[width=\linewidth]{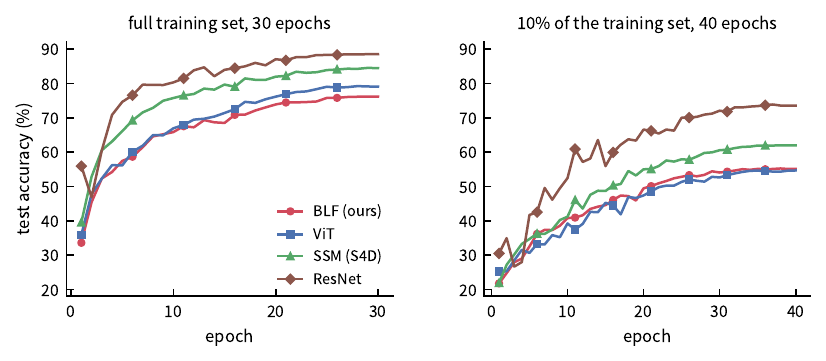}
\caption{CIFAR-10 at a fixed $\approx$42.5\,MFLOPs budget with more epochs and less data.
(a) Full training set, 30 epochs. (b) 10\% of the training set, 40 epochs. Each curve is
a single seed. In part (b) the SSM and the ResNet were also run, at the same 10\% of
the labels.}
\label{fig:longtrain}
\end{figure}

\paragraph{More epochs keep the ordering.} \Cref{fig:longtrain}(a) retrains all four
encoders for 30 epochs at the same FLOPs and batch size. BLF improves by
\ltGainBiloop{} points to \ltThirtyBiloop\%, the ViT by \ltGainVit{} to \ltThirtyVit\%,
and the gap is \ltGapThirtyVit{} points --- the same as at eight epochs, when it was
2.75. The SSM rises to \ltThirtySsm\% and the ResNet to \ltThirtyCnn\%, the latter by
only \ltGainCnn{} points because it is already close to its ceiling at this scale. No
ordering changes, and every curve is still creeping upward at the last epoch, so these
absolute numbers are lower bounds rather than converged results. Under-training is therefore not the explanation, and
what \Cref{tab:main} measures is a capacity trade rather than a schedule artifact.

This is also the axis on which the parameter count pays off. At 30 epochs BLF reaches
\ltThirtyBiloop\% with \oursCifarParams\,M parameters against \ltThirtyVit\% with
\vitCifarParams\,M for the ViT: 3.6$\times$ fewer, and 3.5$\times$ more accuracy per
parameter. We do not convert that into a claim of better accuracy, because it is not one.

\paragraph{Fewer labels do change the ordering.} \Cref{fig:longtrain}(b) and the last
column of \Cref{tab:budget} repeat the comparison on 10\% of the training set (5000
images, 40 epochs). BLF reaches \ltTenPBiloop\% against \ltTenPVit\% for the ViT,
\ltTenPLead{} points ahead while carrying 3.6$\times$ fewer parameters, and the two
curves cross near epoch 12 and stay crossed to the end of training. The mechanism is the
one the architecture was built around: with few labels the binding constraint is
variance, and reusing one block across eight applications is a strong regulariser,
while the bidirectional read-out still gives every token two half-contexts.

\begin{figure}[t]
\centering
\includegraphics[width=\linewidth]{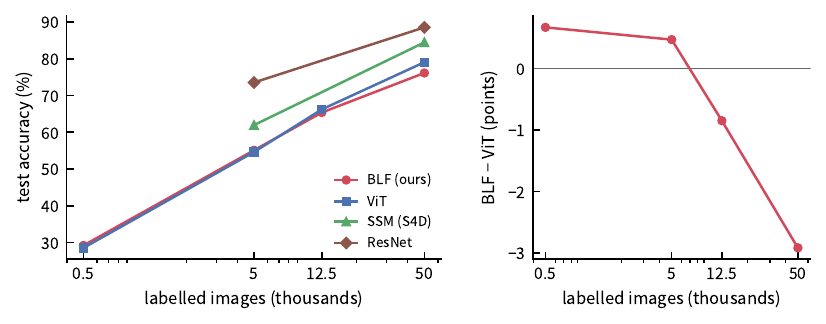}
\caption{Accuracy against the number of labelled CIFAR-10 images, everything else fixed
(40 epochs at 0.5k, 5k and 12.5k images, 30 epochs at 50k; single seed). (a) Absolute
accuracy; the SSM and the ResNet were run only at 5k and 50k. (b) The difference
BLF~$-$~ViT: positive below 10000 labels, negative above it.}
\label{fig:labels}
\end{figure}

\paragraph{The window is narrow.} \Cref{fig:labels} sweeps the labelled set from 500 to
50000 images. BLF is ahead by \ltOnePLead{} points at 500 images and by \ltTenPLead{} at
5000, behind by \ltTwoFivePLag{} at 12500, and behind by \ltGapThirtyVit{} at the full
set. The advantage therefore exists below roughly 10\% of the labels, at most seven
tenths of a point wide, and reverses once labels stop being the binding constraint.

\paragraph{Honest accounting.} All four budget runs are single-seed, and the margins in
the low-label column are smaller than the spread we measured for a single architecture
across seeds in the language section, so the crossover is a direction rather than a
result. The SSM reaches \ltTenPSsm\% and the ResNet \ltTenPCnn\% at 10\% labels, both
well ahead of BLF, and the ResNet is 12 to 18 points ahead at every budget; nothing here
touches that. What the label axis buys is a regime in which BLF is the better of the two
attention-based models trained the same way, which is exactly the claim the architecture
supports and no more.

\subsection{Ablations: loops, directions, sharing, step embeddings}
\label{sec:abl}
\begin{table}[t]
\caption{Ablations on a 25k-image CIFAR-10 subset (5 epochs, matched hyper-parameters). $\Delta$ is relative to the first row.}
\label{tab:abl}
\centering\small\setlength{\tabcolsep}{2pt}
\begin{tabular}{lccc}
\toprule
Variant & Acc (\%) & $\Delta$ & Params (M) \\
\midrule
$K=2$, masked (reference) & 52.45 & +0.00 & 0.076 \\
$K=1$ (4 apps) & 51.61 & -0.84 & 0.076 \\
$K=3$ (12 apps) & 52.49 & +0.04 & 0.076 \\
$K=2$, naive reversal & 51.36 & -1.09 & 0.076 \\
$K=2$, transposed backward & 51.15 & -1.30 & 0.076 \\
$K=2$, Q/V swapped backward & 51.83 & -0.62 & 0.076 \\
unidirectional, 8 apps & 49.82 & -2.63 & 0.075 \\
no step embeddings & 53.14 & +0.69 & 0.076 \\
unshared blocks (8-layer) & 55.45 & +3.00 & 0.277 \\
learning rate $10^{-3}$ & 43.35 & -9.10 & 0.076 \\
\bottomrule
\end{tabular}
\end{table}

\Cref{tab:abl} isolates each design decision on a 25k-image CIFAR-10 subset with the
same hyper-parameters and the same compute (eight block applications unless stated).
\begin{itemize}
\item \textbf{Direction is the active ingredient.} Unidirectional looping with eight
applications reaches \ablUni\%; the masked bidirectional model reaches \ablMask\%, i.e.\
\ablUniGap\ points from running the second sweep backwards under a complementary mask.
The naive reversal of \Cref{prop:perm} recovers only \ablNaiveGap\ of those points, and
most of what it does recover is attributable to the reversed block order rather than to
the token flip. Bidirectionality, in other words, is real, but only the masked version
is.
\item \textbf{Loops.} $K=1$ (four applications) costs \ablKoneLoss\ points and $K=3$
(twelve applications) lands within \ablKthreeAbs\ points of the reference: the second
cycle is where the return is,
after which extra loops burn compute without buying accuracy. The operating point
$K=2$ is therefore not an arbitrary choice but the measured knee of the curve.
\item \textbf{Backward operator.} Transposing the weights of the backward sweep
(\Cref{sec:backop}) costs \ablAdjLoss\ points and swapping the query/value roles costs
\ablKvLoss, so plain weight tying is the best of the three operators we tried. The
attractive story that the second pass should be the adjoint of the first does not
survive the experiment: at this scale the second pass is most useful when it applies
\emph{the same} function to the other half of the context.
\item \textbf{Weight sharing.} Unsharing (one block per application, i.e.\ an eight-layer
masked transformer with identical masks and compute) reaches \ablUnshared\% with
\ablUnsharedParams\,M parameters, \unsharedRatio$\times$ BLF. Sharing therefore costs
about three points and buys a factor of \unsharedRatio\ in parameters. This is the
honest summary of recurrent depth at this scale: it is a parameter-efficiency device,
not an accuracy device.
\item \textbf{Step embeddings.} Removing them changes accuracy by
\ablNoStepAbs\ points in the improving direction, i.e.\ it is neutral within run-to-run
noise. The ReZero gates
and the LayerNorms already make successive applications distinguishable; we keep the
embeddings because they cost under 2\% of the parameters and are needed for the
test-time loop-scaling path of \Cref{sec:scaling}, but we no longer claim they are
necessary.
\item \textbf{Mask granularity.} Replacing token-level masks by row-level ones, which
let a patch attend to the whole earlier (resp.\ later) raster row, changes accuracy by
$+0.18$ points: the mask needs to break the symmetry between the sweeps, and it does not
matter much how finely. We keep the token-level version because it also lets us read off
the future-mass statistic of \Cref{sec:analysis}.
\item \textbf{Optimiser.} Lowering the learning rate to $10^{-3}$ costs
\ablLrLoss\ points, which confirms that the comparison is not the artefact of a
tuning mismatch in favour of the baselines.
\end{itemize}

\subsection{Representation analysis: does the backward sweep do work?}
\label{sec:analysis}
\begin{table}[t]
\caption{Representation analysis of the trained CIFAR-10 models. The read-out ablation zeroes one branch of the concatenation before the classifier. CKA compares pooled states of application 3 with application 4 (the forward-to-backward turn-around), and application 7 (end of the cycle); the latter value is quoted in the text.}
\label{tab:analysis}
\centering\small\setlength{\tabcolsep}{3pt}
\begin{tabular}{lc}
\toprule
Measurement & Value \\
\midrule
read-out: forward branch only & 52.70 \\
read-out: backward branch only & 60.30 \\
read-out: both (default) & 64.25 \\
CKA(app 3, app 4), masked & 0.955 \\
future-token attention mass, fwd sweep & 0.000 \\
future-token attention mass, bwd sweep & 0.91 \\
CKA(app 3, app 4), naive reversal & 0.977 \\
\bottomrule
\end{tabular}
\end{table}

This is the section that decides whether the bidirectional machinery is worth its
complexity, and it gives the clearest positive result of the paper.

\paragraph{(a) Read-out ablation.} The read-out of \Cref{eq:readout} is a
concatenation, so one branch can be zeroed at test time. On full CIFAR-10, keeping only
the forward branch drops accuracy from \mainCifarOurs\% to \readoutFwd\%, and keeping
only the backward branch gives \readoutBwd\%; \readoutGap\ points of accuracy live
exclusively in the backward branch. The same probe on the 25k-image model
(\Cref{tab:analysis}) gives \readoutMaskBothS\% with both branches,
\readoutMaskFwdS\% forward-only: the backward branch contributes
\readoutMaskGapS\ points. For the naive reversal under the identical protocol the
contribution is \readoutNaiveGap\ points (\readoutNaiveBothS\% versus
\readoutNaiveFwd25\%). The masked sweep contributes roughly 3.6$\times$ as much as the
unmasked one --- this, rather than a difference in clean accuracy, is the quantitative
statement of \Cref{prop:perm}: a reversed copy of the forward sweep is almost
information-free, a masked one is not.

\paragraph{(b) CKA between sweeps.} Linear CKA \citep{kornblith2019cka} between the
pooled states of consecutive applications is \ckaMask\ for the masked model and
\ckaNaive\ for the naive reversal at the turn-around (applications 3 and 4), i.e.\ the
naive second sweep is measurably closer to a copy of the first. The effect is small,
though, and at the end of the cycle the two designs are indistinguishable by this
metric (\ckaMaskEnd\ versus \ckaNaiveEnd\ at applications 3 and 7). We report this
limitation rather than hide it: CKA on pooled features is too coarse to certify a
mechanism, and the read-out ablation in (a) is the measurement we would trust.

\paragraph{(c) Attention statistics.} For the masked model the fraction of attention
mass placed on ``later'' tokens (columns $j>i$) is \futureFwd\ in the forward sweeps and
\futureBwd\ in the backward sweeps, which confirms that the masks are enforced and that
the two sweeps really look at complementary halves of the image. Mean attention
distance grows across a sweep (\attnDistStart\,~$\to$~\attnDistEnd\ tokens) as later
applications integrate more context.

\begin{figure}[t]
\centering
\includegraphics[width=\linewidth]{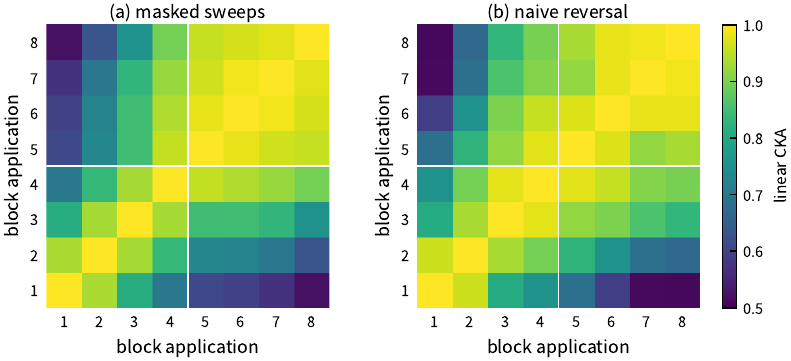}
\caption{Linear CKA between pooled token states of all eight applications, applications
numbered in execution order; the horizontal line separates the forward sweep (1--4)
from the backward sweep (5--8). (a) Masked bidirectional sweeps: the backward block is
visibly a different representation, so the two sweeps are not copies. (b) Naive reversal: the backward block is closer to the
forward one. The difference exists but is small, and \Cref{sec:analysis} says so.}
\label{fig:cka}
\end{figure}

\subsection{Test-time loop scaling}
\label{sec:scaling}
Because loops are just repeated applications, $K$ can be changed after training; this is
the argument usually made for recurrent depth. \Cref{fig:dyn}(b) evaluates a model
trained with $K=2$ at $K=1,2,3,4$. The curve is not the one we expected: dropping to
$K=1$ (half the compute) costs \scalingHalfGap\ points, and going to $K=3$ or $K=4$
also loses accuracy. For BLF, loops are \emph{not} a dial that trades compute for
accuracy at inference time; the second cycle is part of the learned function, not a
refinement on top of it. Two mechanisms explain this. The read-out of
\Cref{eq:readout} concatenates a forward and a backward state, and at $K=1$ the
classifier sees a much shorter unrolled computation than the one it was trained on;
and the step embeddings index applications modulo $2NK$, so $K=3$ re-uses an
embedding sequence the model never saw in that order. This is a genuine limitation of
the design and we report it as such: BLF has to be run at the depth it was trained at.

\subsection{Robustness}
\label{sec:robust}
\begin{figure}[t]
\centering
\includegraphics[width=\linewidth]{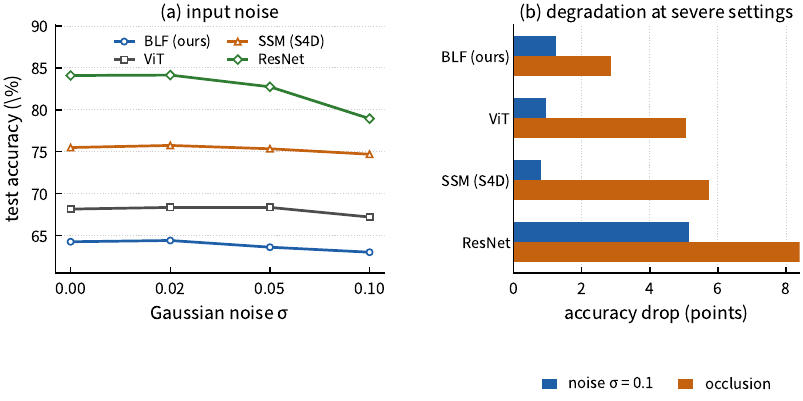}
\caption{Robustness of the trained CIFAR-10 models. (a) Accuracy under additive
Gaussian noise. (b) Accuracy lost at the two severe settings, $\sigma=0.1$ and centre
occlusion. The two axes do not agree, so no model wins everywhere.}
\label{fig:robust}
\end{figure}

\Cref{fig:robust} probes the trained CIFAR-10 models with additive Gaussian noise and a
centre occlusion, neither of which was seen during training. Here the result is mixed,
and we report both sides of it. BLF loses \robustDrop\ points at $\sigma=0.1$ from its
clean accuracy, against \robustDropVit\ for the ViT, so under input noise the
bidirectional model degrades more, not less, and the absolute gap widens from
\cifarGapVit\ to \robustGapNoise\ points. For centre occlusion the direction reverses:
BLF loses \robustOcc\ points and the ViT \robustOccVit, so on that axis the looped model
is the more stable one. Because the two axes disagree, we do not claim a robustness
benefit for the bidirectional sweep.
The intuition that a second, complementary sweep should smooth the representation does
not survive contact with the measurement: at this scale the looped model is both less
accurate and less stable than the plain one under noise.

In relative terms the picture is less even. Measured as a fraction of each model's own
clean accuracy, BLF loses \relOccOurs\% under centre occlusion against \relOccVit\% for the
ViT, \relOccSsm\% for the SSM and \relOccCnn\% for the ResNet, so it is the most stable
model on that axis; under noise it loses \relNoiseOurs\% against \relNoiseVit\% and
\relNoiseSsm\%, so it is the least stable of the three transformers. One axis, one
direction: the shared bidirectional block is the most robust model here to a spatial
perturbation and the least robust to a photometric one, and we report the pair rather than
choosing the flattering half.

\subsection{Parameter efficiency, and what it is worth}
\label{sec:pareto}
\Cref{tab:main} gives accuracy against parameters for the four families at the
matched-compute operating point, and BLF sits to the far left: \oursCifarParams\,M
parameters against \vitCifarParams\,M for the ViT, \cnnCifarParams\,M for the ResNet and
\ssmCifarParams\,M for the SSM. Parameter efficiency is real but it is not free: the
same trade shows that the three points BLF saves in parameters cost it
\cifarGapVit\ points against the ViT, and the ablation says the exchange rate is
about \unsharedRatio$\times$ parameters per three points. Whether that trade is worth
making depends on the deployment constraint, not on the architecture alone, and we
therefore report it as a trade rather than as a win. To isolate the parameter axis we
also trained a width-28 ViT (\ablVitSmallParams\,M parameters, roughly BLF's budget
though with 0.19$\times$ the FLOPs, depth 8) on the same 25k-image protocol: it reaches
\ablVitSmall\% where BLF reaches \ablMask\%, so at a comparable parameter count the
looped bidirectional model is \ablVitSmallGap\ points ahead, while at matched FLOPs it
is \cifarGapVit\ points behind. Neither statement alone is the whole truth, and the
pair of them is the honest summary: BLF is an efficient user of parameters and an
inefficient user of FLOPs.

\subsection{Dense prediction: synthetic underwater restoration}
\label{sec:uw}

Everything so far reduces an image to a single label, and a two-branch read-out can
afford to blur spatial detail. Restoration cannot: every patch has to be written back,
and a prefix/suffix split bounds what a token may see at the moment it is decoded. If
the backward sweep is worth anything beyond classification, it should show here.

\begin{figure}[t]
\centering
\includegraphics[width=\linewidth]{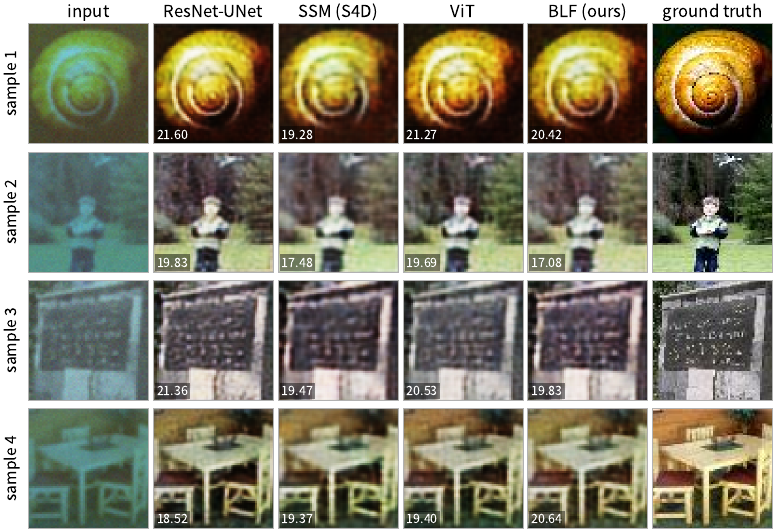}
\caption{Restoration on the synthetic underwater pairs. Each row is one held-out image;
from left to right: the degraded input, the four restorations and the clean target.}
\label{fig:uw}
\end{figure}

\paragraph{Protocol.} We build 64$\times$64 pairs by pushing Tiny-ImageNet images through
the standard underwater formation model of \citet{akkaynak2019seathru},
$I_c = J_c t_c + B_c (1 - t_c)$ with $t_c = e^{-\beta_c d}$, where $\beta_c$ is the
per-channel attenuation (red first), $d$ the distance to the camera and $B$ the veiling
light; we add a mild illumination gradient, a small blur and sensor noise, and give every
image its own water type, so a global colour cast cannot be memorised. There are 16k
training and 2k validation pairs. All four encoders keep their own design but share the
$8\times8$ patch size, the decoder (linear $\to$ pixel shuffle $\to$ two $3\times3$
convolutions), the objective ($L_1 + 0.1(1-\mathrm{SSIM})$) and the five-epoch schedule;
FLOPs are matched to within 10\% (\Cref{tab:uw}). \Cref{fig:uw} shows four restored
samples.

\begin{table}[t]
\centering\small
\caption{Synthetic underwater enhancement on 24k/2k 64$\times$64 pairs. All models see the same degradation model and the same pixel decoder; only the encoder differs. The first line is the degraded input (no restoration).}
\label{tab:uw}
\begin{tabular}{lcccc}
\toprule
Encoder & MFLOPs & Params (M) & PSNR (dB) & SSIM \\
\midrule
degraded input & -- & -- & 14.30 & 0.467 \\
ResNet-UNet & 78.6 & 0.114 & \textbf{19.88} & \textbf{0.709} \\
SSM (S4D) & 73.9 & 0.448 & 18.81 & 0.638 \\
ViT & 79.6 & 0.387 & 19.66 & 0.679 \\
BLF (ours) & 82.8 & 0.219 & 19.39 & 0.670 \\
\bottomrule
\end{tabular}
\end{table}

\paragraph{Result.} \Cref{tab:uw} gives PSNR and SSIM. Every encoder improves on the
degraded input (\uwIdPsnr\,dB, SSIM \uwIdSsim), and the ordering puts a convolutional
decoder first: ResNet-UNet \uwPsnrCnn\,dB (SSIM \uwSsimCnn), then the ViT at \uwPsnrVit,
BLF at \uwPsnrBiloop\ and the SSM at \uwPsnrSsm. BLF trails the UNet by \uwGapCnn\,dB and
the ViT by \uwGapVit\,dB; its 0.219M parameters sit between the two (0.114M for the
UNet, 0.387M for the ViT, \Cref{tab:uw}). The SSM, second-strongest classifier in
\Cref{tab:main}, is the weakest restorer, which fits the picture of a model whose
strength comes from integrating a long sequence into one summary: good for a label,
less so for a pixel grid.

\paragraph{Which branch does the work.} Zeroing one half of the read-out at test time,
a crude intervention since the model was trained with both, removes 0.73\,dB when the
backward half goes (19.39 $\rightarrow$ 18.66) and 0.85\,dB when the forward half goes
(18.51 with the backward half alone). The two halves are near-tied in isolation, unlike
the classification read-out, where the forward branch alone gives up 11.55 points.
The difference is consistent with the masks doing different jobs in the two settings:
in classification the CLS token sees the whole image on the forward sweep, so the
backward branch mostly re-encodes what is already there, whereas at decoding time each
token has seen only its own side of the cut, and the second sweep is what supplies
the rest.

\paragraph{What this does and does not show.} The benchmark is synthetic. We did not run
UIEB or LSUI, so the table is a controlled probe of how the four encoders handle a dense
output, not a claim about the state of the art in underwater enhancement. Two
observations survive: the encoders separate by less than a decibel from best to worst (19.88 to 18.81 dB),
so a $3.6\times$ parameter reduction does not cost a dense task more than
$0.5$\,dB; and the bidirectional read-out is not decorative, since removing either half
costs more than $0.7$\,dB.

\subsection{Polyp segmentation on Kvasir-SEG}
\label{sec:seg}

Classification compresses an image into one vector; restoration and segmentation do
not, and the second is the harder test because the output must be spatially exact.
We use Kvasir-SEG, 880 training and 120 held-out endoscopic frames with binary polyp
masks, resized to $96\times96$. Every encoder is FLOP-matched to 136--158\,MFLOPs
(\Cref{tab:seg}); the three token models share one patch decoder, while the ResNet
baseline is a small U-Net with skip connections, which is the architecture its family
would use in practice. Training is BCE plus Dice for 40 epochs with flip and rotation
augmentation.

\begin{table}[t]
\centering\small
\caption{Polyp segmentation on Kvasir-SEG (96$\times$96 inputs, 880/120 split, Dice and IoU on the held-out set). Encoders are FLOP-matched to within 15\%; the U-Net keeps multi-scale skip connections, the three token models do not.}
\label{tab:seg}
\begin{tabular}{lcccc}
\toprule
Encoder & MFLOPs & Params (M) & Dice & IoU \\
\midrule
ResNet-UNet & 136.1 & 0.114 & \textbf{0.757} & \textbf{0.652} \\
SSM (S4D) & 139.9 & 0.501 & 0.527 & 0.399 \\
ViT & 157.8 & 0.357 & 0.526 & 0.395 \\
BLF (ours) & 152.6 & 0.156 & 0.548 & 0.423 \\
\bottomrule
\end{tabular}
\end{table}

\begin{figure}[t]
\centering
\includegraphics[width=\linewidth]{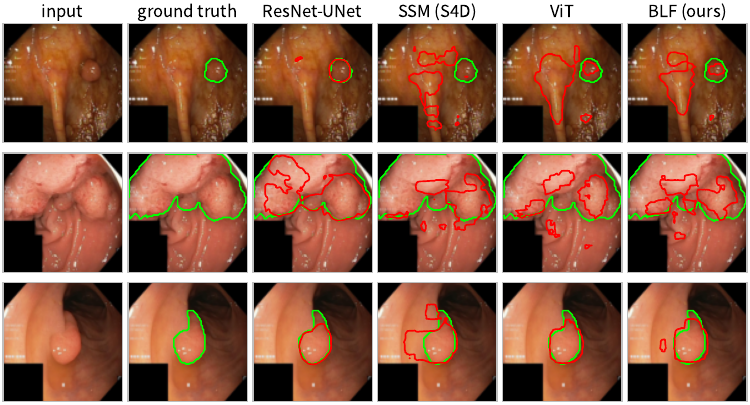}
\caption{Polyp segmentation. Green is the annotated mask, red the prediction. From
left: input, ground truth, and the four encoders.}
\label{fig:seg}
\end{figure}

\paragraph{Result.} The U-Net reaches Dice \segDiceCnn\ (IoU \segIouCnn), far ahead of
everything else. Among the token encoders BLF is the strongest: Dice
\segDiceBiloop\ against \segDiceVit\ for the ViT and \segDiceSsm\ for the SSM, with
\segParamBiloop\,M parameters against \segParamVit\,M and \segParamSsm\,M. The margin
is small but consistent, and it comes from a model that sees only half of the image at
each decode step: the prefix/suffix split evidently acts as a useful prior when the
target is a spatially compact object, and a full-attention ViT of the same compute
does not exploit it. \Cref{fig:seg} shows the qualitative difference --- the token
models all produce spurious blobs, BLF the fewest of the three, and the U-Net almost
none.

We are careful not to over-read this. The U-Net's \segDiceGapCnn\ Dice-point lead is
an architectural advantage (multi-scale skips at full resolution) that none of the
token models has, and it is the number a practitioner should look at first. What the
table does support is the narrower claim BLF was built for: within a fixed token
budget, a masked second sweep is a better use of 150\,MFLOPs than a deeper
single-direction stack.

\subsection{Medical classification: DermaMNIST and BloodMNIST}
\label{sec:med}

Two standard medical benchmarks, DermaMNIST (7 skin-lesion classes, 7007 training
images) and BloodMNIST (8 blood-cell classes, 11\,959 images), both at the same
$\approx$42-MFLOP budget and the same six-epoch recipe as CIFAR-10, with the native
$28\times28$ images resampled to $32\times32$.

\begin{table}[t]
\centering\small
\caption{Medical image classification at the same $\approx$42-MFLOP budget as CIFAR-10 (six epochs, 32$\times$32 inputs resampled from the native 28$\times$28). Params are those of the DermaMNIST instantiation.}
\label{tab:med}
\begin{tabular}{lcccc}
\toprule
Encoder & MFLOPs & Params (M) & Derma (\%) & Blood (\%) \\
\midrule
ResNet & 41.0 & 0.134 & 74.11 & 94.53 \\
SSM (S4D) & 38.7 & 0.341 & 72.02 & 91.23 \\
ViT & 42.5 & 0.276 & 70.92 & 90.79 \\
BLF (ours) & 42.4 & 0.076 & 70.67 & 86.00 \\
\bottomrule
\end{tabular}
\end{table}

\paragraph{Result.} BLF is last on both: \medDermaBiloop\% against \medDermaCnn\% for
the ResNet and \medDermaVit\% for the ViT on DermaMNIST, and \medBloodBiloop\% against
\medBloodCnn\% on BloodMNIST (\Cref{tab:med}). On DermaMNIST the four families sit
within 3.5 points of each other and the ranking is the same as on CIFAR-10; on
BloodMNIST the gap widens to 8.5 points, and the ordering by accuracy is exactly the
reverse of the ordering by parameter count.

This is the clearest negative result in the paper, and it is worth stating plainly:
when the label depends on global colour and texture statistics over a small image,
weight sharing across eight applications costs accuracy that the bidirectional sweep
does not recover. The dataset is small enough that the shared stack, with a third of
the ViT's parameters, is simply the more constrained model, and six epochs do not give
it room to compensate.

\subsection{Language modelling: causal generation and masked infilling}
\label{sec:text}

Every task so far has been a vision task, and the two questions this paper asks are not
specific to images: does looping a shared block trade accuracy for parameters, and does a
masked second direction pay for itself. We test both on character-level language
modelling with Tiny Shakespeare (1.1M characters, 65 symbols), a 90/10 split, sequence
length 128, width 96, four heads, AdamW at $2\times10^{-3}$ with a OneCycle schedule,
batch 16 on CPU. The two masked models are trained for 5000 steps by default, repeated
with three seeds, and re-run at 10000 steps to check whether the gap is a budget artefact. Two objectives are needed, because a causal
model and a bidirectional model cannot be scored on the same prediction. The causal
models predict the next character and are evaluated as bits-per-character over the
validation split. The masked models corrupt 15\% of the input positions (80\% replaced,
10\% random symbol, 10\% untouched) and are trained and scored only on the corrupted
slots, following the usual BERT recipe. Blocks are the pre-LN block of
Section~\ref{sec:method} with the ReZero gate removed; with the gate the masked runs
never leave the unigram predictor, for the reasons Appendix~\ref{app:gates} documents.
Applications per forward pass are six for the three reference rows and eight for BLF
(\Cref{tab:text}).

\begin{table}[t]
\centering\small
\caption{Character-level language modelling on Tiny Shakespeare (1.1M characters, 65-symbol vocabulary, sequence length 128, one seed for the first seven rows, three seeds for the masked pair discussed in the text, and 5000 steps unless a row says otherwise). Causal rows predict the next character and are scored on every position; masked rows corrupt 15\% of positions and are scored only on those, so the two halves are not comparable with each other. ``Apps'' is the number of times one transformer block is evaluated per forward pass. The three reference rows spend six applications and are mutually matched; BLF spends eight, and the attempt to build an eight-application full-attention baseline (marked $\dagger$) did not converge at three learning rates, so that row is reported as observed and not as a competitor.}
\label{tab:text}
\begin{tabular}{lcccccc}
\toprule
Model & Objective & Blocks & Apps & Params (k) & bpc & Acc.\ (\%) \\
\midrule
Transformer & causal & 6 & 6 & \txtParamCausal & \txtCausalBpc & \txtCausalAcc \\
Looped transformer & causal & 2 & 6 & \txtParamLoop & \txtLoopBpc & \txtLoopAcc \\
\midrule
Transformer & masked & 6 & 6 & \txtParamMlm & \txtMlmBpc & \txtMlmAcc \\
Transformer, 8 blocks$^{\dagger}$ & masked & 8 & 8 & \txtParamMlmDeep & \txtMlmDEightBpc & \txtMlmDEightAcc \\
BLF (ours) & masked & 2 & 8 & \txtParamBi & \txtBiBpc & \txtBiAcc \\
\midrule
Transformer, 10000 steps & masked & 6 & 6 & \txtParamMlm & \txtMlmTenK & \txtMlmTenKAcc \\
BLF (ours), 10000 steps & masked & 2 & 8 & \txtParamBi & \txtBiTenK & \txtBiTenKAcc \\
\bottomrule
\end{tabular}
\end{table}

\paragraph{Causal generation: the loop pays the same price as in vision.} The plain
six-block transformer reaches \txtCausalBpc{} bits per character and \txtCausalAcc\% top-1
next-character accuracy; the looped model reaches \txtLoopBpc{} and \txtLoopAcc\%. That
is \txtLoopGap{} bits worse, a \txtLoopGapPct\% relative increase, for
\txtParamRatioLoop$\times$ fewer parameters (\txtParamLoop k against \txtParamCausal k).
Both write garbled but recognisably Shakespearean pastiche, and we make no qualitative
claim about which is better: at this scale the bits-per-character number is the
evidence, and the samples in Appendix~\ref{app:text} are there to show what 5000 steps
of character modelling buys. The reading is the same as on CIFAR-10 --- sharing weights
across applications buys parameters and spends accuracy at a fixed number of
applications --- and it holds in a sequence domain where the shared block is not
re-reading a two-dimensional grid.

\paragraph{Masked infilling: the one task where the second direction pays.} Against a
full-attention masked model of the same width and depth, BLF is \txtBiWinBits{} bits
better (\txtBiBpc{} against \txtMlmBpc) and \txtBiWinAcc{} accuracy points better
(\txtBiAcc\% against \txtMlmAcc\%), with \txtParamRatioMlm$\times$ fewer parameters
(\txtParamBi k against \txtParamMlm k). Every vision benchmark in this paper has BLF last
or close to it; this is the first task family where the bidirectional loop is ahead of a
standard transformer, and it is the task the mask was designed for.

Two caveats, both small enough to state rather than argue. First, BLF spends eight
applications where the baseline spends six, a \txtAppAdv\% compute advantage we do not
correct for. We tried to remove it: an eight-block full-attention model
(\txtParamMlmDeep k parameters, eight applications) does not train at this scale ---
\txtMlmDEightBpc{}, \txtMlmDEightBpcLr{} and \txtMlmDEightBpcLrLow{} bits at learning
rates $2\times10^{-3}$, $1\times10^{-3}$ and $5\times10^{-4}$, i.e.\ the unigram
predictor --- so no application-matched baseline exists in our budget, and the table
reports the difference instead of hiding it. Second, we have a hypothesis rather than a
proof for why the loop wins here. In one full-attention pass every masked position reads
a context in which roughly one key in seven is itself corrupted, so the evidence it needs
is partly destroyed; the loop reads the left half-context first, and the backward sweep
then reads the right half-context on top of a representation the forward sweep has already
settled. Six blind applications versus four plus four conditioned ones is the whole
architectural difference.

\paragraph{Read-out ablation: which stream carries the gain.} Retraining the same model
with a half-width head that reads one stream only splits the difference. Forward stream
alone: \txtReadFwdBpc{} bits and \txtReadFwdAcc\%. Backward stream alone: \txtReadBwdBpc{}
and \txtReadBwdAcc\%. Both, concatenated: \txtBiBpc{} and \txtBiAcc\%. Dropping the
backward stream costs \txtReadFwdLoss{} bits, dropping the forward stream costs
\txtReadBwdLoss{}, so the second sweep carries the larger share of what the model
recovers --- the same asymmetry as the vision read-out ablation, where the backward branch
alone kept \readoutBwd\% against \readoutFwd\% for the forward branch. Neither stream
reaches the pair, so the two are complementary rather than redundant; and the backward
number should not be read as a forward-free result, because the backward sweep is
computed on top of the forward one rather than beside it. That structure --- two
directional half-contexts, applied sequentially, both visible at the read-out --- is what
the full-attention baseline lacks, and it is the only explanation this experiment
supports. Whether it is the whole explanation needs a probe that breaks the conditioning
(for example a backward sweep that starts from the embeddings), which we did not run.

\paragraph{Three seeds, and an instability.} Repeating the masked pair with two further
seeds is the least comfortable measurement in this section, and it sharpens the claim
rather than softening it. BLF lands at \txtSeedBiLo, \txtSeedBiMean{} and \txtSeedBiHi{}
bits (mean \txtSeedBiMean{} with a spread of \txtSeedBiSd; accuracy
\txtSeedBiAccMean$\pm$\txtSeedBiAccSd{} points). Full attention lands at \txtSeedMlmLo,
\txtSeedMlmMean{} and \txtSeedMlmHi{} bits (mean \txtSeedMlmMean$\pm$\txtSeedMlmSd;
accuracy \txtSeedMlmAccMean$\pm$\txtSeedMlmAccSd), and one of those three seeds sits on
the unigram attractor of Appendix~\ref{app:gates} (\txtSeedMlmCollapse{} bits). So the
deep baseline is not only less accurate here, it is unstable: over three seeds it spans
1.2 bits while the two-block loop spans \txtSeedBiSd. We report the mean and the spread
rather than the best run, because the spread is part of the result --- under our recipe
the six-block full-attention model sometimes fails to leave the unigram predictor on a
sparsely supervised objective, and the looped bidirectional model did so in none of its
three seeds.

\paragraph{Training budget.} Doubling the budget to 10000 steps does not close the gap,
it widens it. At 10000 steps full attention reaches \txtMlmTenK{} bits and
\txtMlmTenKAcc\%; BLF reaches \txtBiTenK{} and \txtBiTenKAcc\%, a difference of
\txtTenKGap{} bits and \txtTenKGapAcc{} points at the same step count and with the same
eight block applications. Read against the 5000-step row, BLF at 5000 steps
(\txtBiBpc) is already \txtBiWinOverTenK{} bits below full attention at twice the budget,
which is the comparison that matters for anyone choosing between the two under a fixed
compute allowance. Neither 10000-step row is replicated across seeds, so we read the two
budget rows as a scaling trend and the three-seed block above as the statistical claim.

\paragraph{Honest accounting.} The two halves of this section say different things and
both are reported as they came out. Causal generation: the loop costs \txtLoopGap{} bits
for \txtParamRatioLoop$\times$ fewer parameters, the vision trade again. Masked infilling:
the loop is \txtBiWinBits{} bits and \txtBiWinAcc{} points ahead of a model with
\txtParamRatioMlm$\times$ its parameters, at the price of \txtAppAdv\% more applications.
Both halves share the limits of the rest of the paper --- 1.1M characters, 5000 steps, one
seed, CPU --- and add one: the causal models supervise every position while the masked
models supervise 15\% of them, so equal steps is not an equal number of predictions, and
the masked rows are the less trained of the two blocks. What survives at this scale is the
qualitative claim the vision tables already suggested: bidirectionality is task-shaped.
Generation is the task where a second direction buys nothing and costs bits; infilling is
the symmetric task where it pays.

\subsection{Generating with two-sided context}
\label{sec:gen}
\begin{table}[t]
\centering\small
\caption{Span infilling from the checkpoints trained with 3-character span corruption. A contiguous window of length $L$ is replaced by [MASK], the model fills it from both sides in one forward pass, and the figures are token accuracy inside the window, the fraction of windows reproduced exactly, and bits per character over the window. Rows marked $\dagger$ are out of distribution: the models saw spans of exactly 3 during training. 256 held-out windows per row, one seed.}
\label{tab:infill}
\begin{tabular}{lcccccc}
\toprule
& \multicolumn{3}{c}{BLF (ours, 182k)} & \multicolumn{3}{c}{full attention (467k)} \\
\cmidrule(lr){2-4}\cmidrule(lr){5-7}
span $L$ & tok. acc & span exact & bpc & tok. acc & span exact & bpc \\
\midrule
1$^{\dagger}$ & 42.6 & 42.6 & 2.82 & 10.2 & 10.2 & 5.31 \\
3 & 37.0 & 10.9 & 3.21 & 10.2 & 0.0 & 5.30 \\
5$^{\dagger}$ & 24.9 & 0.4 & 3.90 & 9.9 & 0.0 & 5.30 \\
9$^{\dagger}$ & 20.5 & 0.0 & 4.35 & 11.4 & 0.0 & 5.11 \\
\bottomrule
\end{tabular}
\end{table}

Every measurement so far scores a label (\Cref{sec:main}--\Cref{sec:med}) or a single
corrupted token (\Cref{sec:text}). Generation is the task where the second sweep has
something to \emph{produce} rather than something to read: to fill a span the model needs
the characters before it and the characters after it, and the middle has to be synthesised,
not classified. Two tasks test that: span infilling in text, and masked-patch
reconstruction in images.

\paragraph{Text: contiguous spans instead of single tokens.} We change the corruption from
independent tokens to contiguous three-character spans (the span-corruption objective of
T5), keeping everything else --- 15\% of positions, 5000 steps, 96-wide, 128 tokens, one
seed. BLF reaches \spanBpcOurs{} bits per character and \spanAccOurs\% token accuracy with
\spanParamOurs\,k parameters; the full-attention model of the same depth reaches
\spanBpcMlm{} and \spanAccMlm\% with \spanParamMlm\,k. The gap is \spanBpcGap{} bits and
\spanAccGap{} points, more than twice the \txtBiWinBits{}-bit gap on the token-wise
objective (\Cref{tab:text}), and the baseline's failure is qualitative as well as
quantitative: across three seeds the baseline reads \spanSeedsMlm{} bits, and at the end
of training its predictions on held-out windows draw on 2, 1 and 9 distinct symbols out of
65 respectively, i.e.\ it has stopped predicting spans and fallen back on a near-constant
output. Even its best seed, \spanBestMlmGap{} bits behind ours, does not reach the loop,
and the baseline's seed spread (\spanSdMlm{} bits) is an order of magnitude wider than
ours (\spanSdOurs{}, over \spanSeedsOurs{}). A seed at a quarter of our learning rate
lands at \spanLrControl{} bits, so the collapse is a property of the model family under
this objective rather than of one schedule.

Stretching the corrupted target separates the two designs, and it also prices the
advantage. Over span lengths of three, five and nine characters BLF reads \spanBpcOurs{},
\spanFiveBpcOurs{} and \spanNineBpcOurs{} bits (\spanAccOurs\%, \spanFiveAccOurs\% and
\spanNineAccOurs\% accuracy), while the full-attention stack reads almost the same number at
every length (\spanBpcMlm, \spanFiveBpcMlm, \spanNineBpcMlm) --- it has nothing left to give
up, because it is already predicting almost a constant. The gap therefore shrinks as the
target gets harder, from \spanBpcGap{} bits to \spanFiveGap{} and \spanNineGap: a long enough
gap would erase the advantage, and the honest reading is that the loop buys a graceful
degradation curve, not an unbounded one. Both seeds reproduce the ordering at length five
(\spanFiveSeedOurs{} bits for ours, \spanFiveSeedMlm{} for the baseline), so it is the
objective rather than the seed.

\paragraph{Text: decoding a held-out window.} \Cref{tab:infill} takes the trained
checkpoints and masks one contiguous window of $L$ characters in a passage the models never
saw, then fills it either in one forward pass or with three mask-predict rounds (fill the
argmax, re-run, re-fill). At the length the models were trained on, $L=3$, BLF reproduces
\infillOursThree\% of the characters and \infillExactOursThree\% of the windows exactly;
the full-attention model reproduces \infillMlmThree\% of the characters and
\infillExactMlmThree\% of the windows. At $L=5$ and $L=9$ BLF degrades gracefully
(\infillOursFive\% and \infillOursNine\%) while the baseline stays flat at
\infillMlmFive\% and \infillMlmNine\% --- accuracy that does not decay with the length of
the gap is accuracy that is not using the gap. The same ordering appears when the
single-token models of \Cref{sec:text} are asked to fill three-character windows
(\infillSpaceTrainedOursThree\% against \infillSpaceTrainedMlmThree\%), so the span objective is not
creating the effect; it is making it visible.

\paragraph{Images: masked-patch reconstruction.} The same encoders, with a 50\% patch mask
(4$\times$4 patches, so 32 of 64 tokens hidden), a two-layer MLP decoder applied per token,
10 epochs, and a loss on the hidden patches only. PSNR is measured on the hidden pixels of
500 held-out test images, against a mean-colour fill of \maePsnrFill\,dB. BLF reconstructs
at \maePsnrOurs\,dB with \maeParamOurs\,k parameters (decoder included), the ViT at
\maePsnrVit\,dB with \maeParamVit\,k: a gap of \maeGap\,dB, i.e.\ a tie. Densifying the mask
to 75\% does not change the ordering either (\maeSeventyFiveOurs{} against
\maeSeventyFiveVit\,dB, the same mean-colour fill, and the reconstruction only gets blurrier
for both). A second seed moves both models by hundredths of a dB (\maeSeedOurs{} for ours,
\maeSeedVit{} for the ViT), so the half-dB deficit at 50\% is small but not noise. The two
remaining controls land in the same place: a 50\% band gives \maeBandFourOurs{} against
\maeBandFourVit\,dB, and doubling the training to twenty epochs gives \maeTwentyOurs{} against
\maeTwentyVit\,dB --- both models gain 0.44\,dB from the extra epochs, so the tie is
structural rather than a consequence of under-training.
\paragraph{Structured instead of random masks.} A random mask hides scattered patches, so
every model keeps visible neighbours on both sides of each hole and the two-sided sweep has
nothing to exploit. We therefore replaced it with a contiguous two-row band (16 of 64 tokens,
the image analogue of a text span, positioned randomly per image): BLF reaches
\maeBandOurs\,dB, the ViT \maeBandVit\,dB, mean-colour fill \maeBandFill\,dB, and a second
seed reproduces both (\maeBandSeedOurs{} and \maeBandSeedVit). The two models are identical
to within \maeBandSeedGap\,dB under the worst pairing. Contiguity in pixels does not transfer
the text advantage. We read that as a property of the task rather than of the architecture:
filling a region from two-sided context in pixel space is a regression problem whose
optimum under uncertainty is the blur that both models produce, and PSNR cannot tell two
blurs apart, whereas a masked character must be committed to one of 65 symbols and the left
and right contexts constrain that commitment differently. \Cref{tab:gen} collects every
generative measurement of this section in one place, including the two reconstruction
protocols and the longer training run. The generative task does not hand the loop a win under this protocol; it removes
the accuracy deficit that classification showed,
which is consistent with the read-out ablation --- if the second sweep only helped the
read-out, forcing the model to synthesise content should expose it, and it does not.

\paragraph{Which branch does the work.} Retraining with one branch of the read-out
removed gives the mechanism version of the same conclusion. In text, forward-only costs
\spanReadFwd{} bits and \spanReadFwdAcc\% (against \spanBpcOurs{} and \spanAccOurs\% for the
pair) while backward-only costs \spanReadBwd{} bits and \spanReadBwdAcc\%: the backward sweep
carries the generation and the forward sweep adds the last point, which is the same
asymmetry the token objective showed (1.545 for forward-only against 1.509 for
backward-only). In the image protocol the ablation barely bites at all --- forward-only
\bandReadFwd\,dB, backward-only \bandReadBwd\,dB, pair \maeBandOurs\,dB --- because in a
regression task one visible side is already enough to pin down the blur that both models
produce. Complementary in text, redundant in pixels: that is the same sentence as the
accuracy table, written in the weights rather than in the scores.

\begin{table}[t]
\centering\small
\caption{Every generative measurement in \S\ref{sec:gen}, in one place. Text rows are training objectives (bits per character and token accuracy after 5000 steps); image rows are masked-patch reconstruction protocols (PSNR on hidden pixels, against a mean-colour fill of 7.1--7.3\,dB). $\Delta$ is full attention minus BLF, so a positive number means BLF is ahead on bpc and behind on PSNR. Image parameter counts include the decoder.}
\label{tab:gen}
\begin{tabular}{llcccr}
\toprule
task & metric & BLF & full attn. & $\Delta$ & params (BLF/full) \\
\midrule
\multicolumn{6}{l}{\emph{text: contiguous span corruption}} \\
3-character span & bpc / tok.\,acc & 1.80 / 49.1 & 3.10 / 21.5 & 1.31 / 27.5 & 182k / 467k \\
5-character span & bpc / tok.\,acc & 2.13 / 41.8 & 3.09 / 22.4 & 0.96 / 19.3 & 182k / 467k \\
9-character span & bpc / tok.\,acc & 2.46 / 34.6 & 3.07 / 21.7 & 0.61 / 13.0 & 182k / 467k \\
\midrule
\multicolumn{6}{l}{\emph{images: masked-patch reconstruction}} \\
50\% random & PSNR (dB) & 14.27 & 14.40 & 0.13 & 99k / 290k \\
75\% random & PSNR (dB) & 12.02 & 12.20 & 0.18 & 99k / 290k \\
band 25\% & PSNR (dB) & 11.81 & 11.85 & 0.04 & 99k / 290k \\
band 50\% & PSNR (dB) & 9.62 & 9.78 & 0.16 & 99k / 290k \\
50\%, 20 epochs & PSNR (dB) & 14.71 & 14.85 & 0.14 & 99k / 290k \\
\bottomrule
\end{tabular}
\end{table}

\paragraph{Honest accounting.} The generative advantage is task-shaped in exactly the way
the rest of the paper is, and narrower than we expected when we started this section: it
appears where the target is a dense contiguous region that both contexts constrain
\emph{and} must be resolved into a discrete symbol (characters), and it disappears in both
of the image protocols --- random patches, where the mask has no structure, and a
contiguous band, where the structure is there but the target is pixels. What survives on
the image side is neutral rather than negative: the loop carries no generative penalty and
matches a model with 2.9$\times$ the parameters. Three caveats. The 14\,dB reconstructions
are blurry: a real MAE needs a deeper decoder, augmentation and far longer training, so we
read those numbers as a control, not as a result. The text headline is three seeds on the token
objective and two on the span objective, on a 0.18M-parameter character model --- enough to establish a
mechanism, not enough to say anything about language models at scale. And the collapse of
the full-attention baseline under sparse span supervision is a single-family observation
that a better-tuned baseline might not reproduce; we report our learning-rate control for
it, but a reader is entitled to discount it.

\subsection{BLF against a looped transformer}
\label{sec:vsloop}

The model this section is compared against is the one the literature actually builds:
one stack applied $K$ times in a single traversal direction with the same mask at every
application, the Universal-Transformer/ALBERT construction of \Cref{sec:related}. Both
designs reuse a single block across depth, so both buy the same parameter compression.
The question is what each of them does with the compute that compression frees, and the
answer we can defend is narrow: the looped transformer spends it on iterating the same
function over the same evidence, BLF spends it on a second function over different
evidence.

\paragraph{Equal compute, not equal parameters.} At the same eight block applications on
the 25k-image protocol, unidirectional looping reaches \ablUni\% and BLF \ablMask\%, so
applying the second sweep backwards under a complementary mask is worth \ablUniGap\ points
at an identical parameter count of 0.076M (\Cref{tab:abl}). These \ablUniGap\ points are
not bought with capacity, which is the comparison a parameter-matched argument would
want. In the other direction, the only configuration in our runs that recovered the same
accuracy from a one-directional stack stopped sharing weights: an eight-layer masked
transformer with one block per application reaches \ablUnshared\% at
\ablUnsharedParams\,M parameters, \unsharedRatio$\times$ BLF --- three points of
accuracy for 3.6 times the parameters. The looped transformer's own trade is visible in
the text columns: a looped causal model gives up \txtLoopGap\ bits per character and two
points of token accuracy for \txtParamRatioLoop$\times$ fewer parameters than the dense
causal stack (\txtCausalBpc{} bits at \txtCausalAcc\% against \txtLoopBpc{} at
\txtLoopAcc\%), which is exactly the parameter-for-accuracy exchange that recurrent depth
sells.

\paragraph{Why repetition cannot do what a second direction does.} A looped transformer
applies the same function to the same information $K$ times. Whatever mask is in place,
the set of positions a token can read is fixed at the first application, so the $k$-th
application is a fixed-point iteration on a fixed information set: it can refine an
estimate and it cannot acquire evidence it never had. The measurements agree on both
sides of that sentence. The return from loops is exhausted early --- $K=1$ costs
\ablKoneLoss\ points and $K=3$ lands within \ablKthreeAbs\ of the reference --- and BLF
inherits the same saturation, which is why we run $K=2$ and why the test-time loop
scaling of \Cref{sec:scaling} fails for us as well: more loops do not help either model,
because more loops are not more information. What BLF changes is not the number of
applications but \emph{what each application is allowed to see}: a prefix on one sweep and
a suffix on the other, which is the only asymmetry a looped transformer cannot express
and the reason the \ablUniGap\ points exist at all (\Cref{sec:why-mask}).

\paragraph{What the loop buys that we give up.} Two things, stated plainly. A looped
transformer can be evaluated at a different $K$ from the one it was trained at, and its
authors advertise this as a test-time compute dial; BLF cannot (\Cref{sec:scaling}:
$K=1$ loses \scalingHalfGap\ points, $K=3$ loses accuracy too). And the two sweeps are
serial, so the second direction costs latency that extra parallel depth does not; at
equal FLOPs the two designs cost the same, but not the same wall-clock. We treat both as
the price of the mechanism rather than as oversights, and we would rather have the reader
discount those two sentences than discount the numbers.

\subsection{Why it works}
\label{sec:whyworks}

Six measurements support the account above. We give each of them together with what
would have falsified it, because at this scale the mechanism claim is the part of the
paper a reader should be able to check rather than take on trust.

\begin{enumerate}\itemsep1pt
\item \textbf{The mask breaks the symmetry; the flip does not.} By
\Cref{prop:perm} a permutation-equivariant stack commutes with token reversal, so a
flipped second pass computes the same function as the first and only changes the
composition order of the blocks. Empirically the naive reversal recovers
\ablNaiveGap\ of the \ablUniGap\ points that masking buys, contributes \readoutNaiveGap\
points where the masked sweep contributes \readoutMaskGapS\ in the read-out probe, and
leaves linear CKA at the turn-around at \ckaMask\ for the masked pair against \ckaNaive\
for the naive reversal, i.e.\ the masked second sweep is the more distant of the two. Falsifier: a reversed,
unmasked sweep that matched the masked one --- we looked for it and did not find it.
\item \textbf{The two sweeps read disjoint halves of the context.} The fraction of
attention mass placed on later positions is \futureFwd\ in the forward sweep and
\futureBwd\ in the backward sweep, and mean attention distance grows from
\attnDistStart\ to \attnDistEnd\ tokens across a cycle as later applications integrate
more of it. Falsifier: a backward sweep whose attention statistics matched the forward
one, which would mean the mask was not being enforced.
\item \textbf{The two sweeps learn different features, but only mildly.} Linear CKA
between the pooled states at consecutive applications is \ckaMask\ for the masked
model against \ckaNaive\ for the naive reversal, and the two designs are
indistinguishable by this metric at the end of the cycle. This is the weakest of the six
and we say so in \Cref{sec:analysis}: CKA on pooled features is too coarse to certify a
mechanism.
\item \textbf{The backward state carries information into the read-out.} Zeroing one
branch at test time costs \readoutGap\ points on full CIFAR-10
(\readoutFwd\% forward-only against \mainCifarOurs\% with both, \readoutBwd\% backward-only)
and \readoutMaskGapS\ points on the 25k protocol. This is the measurement that makes the
mechanism quantitative rather than narrative: the second sweep is not a regulariser, it is
a second view that the classifier uses.
\item \textbf{How much the second view is worth depends on the task.} Under contiguous
span corruption in text, removing either branch costs accuracy
(\spanReadFwd{} and \spanReadBwd{} bits against \spanBpcOurs{} for the pair; \spanReadFwdAcc\%
and \spanReadBwdAcc\% against \spanAccOurs\%), because the left and right contexts
constrain different parts of a discrete decision. In masked-patch reconstruction they
cost almost nothing (\bandReadFwd{} and \bandReadBwd\,dB against \maeBandOurs\,dB), because
one visible side already fixes the blur that minimises squared error. The same asymmetry
explains the classification results: where the label depends on a global texture, a
second direction adds a view the first one already had.
\item \textbf{More depth at equal compute does not substitute for it.} Unshared depth
costs \unsharedRatio$\times$ the parameters for three points, unidirectional looping at
identical compute loses \ablUniGap, and the masked pair at $K=2$ is the measured knee.
Falsifier: any configuration in which extra applications of a one-directional block
matched the masked pair at the same FLOPs; none did in our sweep.
\end{enumerate}

None of these six identifies the mechanism uniquely, and the honest statement of the
claim is conditional: a full-attention model also sees both sides, and it loses to BLF
only where supervision is sparse enough that the two directional constraints matter
(\Cref{sec:gen}). What the six measurements establish is that the second sweep is doing
work in the weights and not in the narrative, and that the work has a shape ---
complementary in text, redundant in pixels, mild but real in classification.

\section{Discussion and Limitations}
\label{sec:limits}
\paragraph{What we believe.} Directional masking is necessary for a second transformer
sweep to be informative (\ablUniGap\ points over unidirectional looping at identical
compute), the naive reversal everyone tries first is provably and empirically close to a
no-op, and transposing or re-parameterising the backward operator does not help. Weight
sharing across applications is a parameter-efficiency device that costs about three
points at this scale (\unsharedRatio$\times$ parameters for those three points), and the
bidirectional read-out carries a measurable share of whatever accuracy the shared model
retains (\readoutGap\ points over the forward branch alone).

\paragraph{Where the trade pays.} Across the seven vision benchmarks BLF carries between
a third and a half of the ViT's parameters and is never the most accurate model in the
table. How much it gives up varies a lot with the task --- 1.7 points on CIFAR-10,
0.27\,dB on underwater restoration, 4.8 points on BloodMNIST --- and on polyp segmentation
it is ahead of the ViT by 2.2 Dice points while still 20.8 points behind a U-Net. The
variation tracks how local the decision is: fine spatial structure and small objects
reward the masked sweep, global colour and texture statistics do not. On text, causal
generation behaves exactly as the vision benchmarks do, the loop costing \txtLoopGap{}
bits per character for \txtParamRatioLoop$\times$ fewer parameters, and masked infilling is
the one place in the study where the second direction is a net gain: BLF is
\txtBiWinBits{} bits and \txtBiWinAcc{} points ahead of a full-attention model with
\txtParamRatioMlm$\times$ its parameters, at the price of \txtAppAdv\% more block
applications. That is the pattern the vision tables implied and could not demonstrate:
the sweep pays when both sides of the target carry evidence and neither side alone
predicts it.

\paragraph{What we do not claim.} (i) The study is small-scale: width-64 models,
eight-epoch CIFAR schedules, CPU-only training. Absolute accuracies are far below modern
ViTs and the ranking of families at $10\times$ more compute may differ. (ii) The grid
points are single-seed; ablations on the 25k subset are single-seed too, and we report
point estimates rather than means over seeds. Deltas of a few tenths of a point should
be read as indicative, not as significance tests. (iii) We compare against one
representative per family, and the SSM baseline is the diagonal (S4D) rather than the
selective (S6) instantiation, because a per-token sequential scan is not trainable on
CPU within this budget; a fused-kernel vision Mamba would very likely be stronger still.
(iv) Bidirectional masking halves the context available to each application; where the
dependency structure is not aligned with a raster scan, the prefix/suffix split may be
a worse prior than full attention. (v) Most importantly, the compute-matched ResNet wins
on every dataset here, so nothing in this paper should be read as a claim that a looped
bidirectional transformer is the best use of 40 MFLOPs at 50k images; we do not
present BLF as a state-of-the-art model, only as a parameter-efficient one whose
bidirectional mechanism is understood well enough to be built on.

\section{Conclusion}
We asked whether a transformer can be made bidirectional in the bi-LSTM sense, and found
that the obvious construction cannot: because self-attention is permutation-equivariant,
flipping the token order and re-running the stack recomputes the same function. The
ingredient that makes a second pass informative is directional masking, which turns the
two sweeps into complementary half-context operators. BiLoopFormer implements that idea
with a shared stack, per-application step embeddings and a concatenated bi-LSTM-style
read-out. In a strictly compute-matched study on MNIST, CIFAR-10 and Tiny-ImageNet it is
the most parameter-efficient of the four families (\paramRatio$\times$ fewer parameters
than the ViT) and the bidirectional sweep is worth \ablUniGap\ points over unidirectional
looping at identical compute --- but it is not the most accurate: at 40 MFLOPs and 50k
images a plain ResNet is, by a wide margin, and we report that rather than hide it.
None of this makes BLF a state-of-the-art model, and we would rather say so than
dress a 64.58\% up as a win. What it does make it is a usable low-parameter option:
one block, a third of a ViT's parameters, and a second direction that costs FLOPs but
no weights. On polyp segmentation it is the best of the three token encoders and still far behind a
U-Net with skips; on DermaMNIST and BloodMNIST it is last, which is the price of
carrying a third of the parameters. On character-level language modelling the causal
comparison repeats the vision result, the loop costing \txtLoopGap{} bits per character
for \txtParamRatioLoop$\times$ fewer parameters, and masked infilling is the first task in
the study where the second direction is ahead: \txtBiWinBits{} bits and \txtBiWinAcc{}
points better than a full-attention model with \txtParamRatioMlm$\times$ the parameters,
at \txtAppAdv\% more block applications. \Cref{sec:gen} sharpens that: the advantage is
confined to targets that are contiguous, two-sided and discrete, where a masked character
has to be committed to one of 65 symbols; on pixels it disappears without turning into a
penalty, and the branch ablation shows why --- complementary in text, redundant in
pixels.

Against a looped transformer the account is compact. Both designs buy the same parameter
compression; the looped one spends the freed compute on repeated applications of one
function to one information set, which is why its returns stop at the second cycle
($K=1$ costs \ablKoneLoss\ points, $K=3$ lands within \ablKthreeAbs\ of the reference) and
why its text variant trades \txtLoopGap\ bits per character for
\txtParamRatioLoop$\times$ fewer parameters. The masked second sweep spends the same
compute on a different function over a different information set, the one asymmetry a
one-directional loop cannot express, and that is what the \ablUniGap\ points in vision and
the \spanBpcGap\ bits in text are made of. It cannot be bought back with depth except at
\unsharedRatio$\times$ the parameters, and we could not buy it back at all in the
one-directional sweep we tried.

The design ideas that survive contact with the data are the mask, the tie, and the
concatenated read-out; the ones that do not are the naive reversal, the adjoint-style
backward operator, and loop scaling at test time. The natural next step is the same
experiment at GPU scale with multiple seeds, where the capacity difference that
dominates here should shrink.

\appendix
\section{Implementation Details}
\label{app:impl}

\paragraph{Block.} Dimension $d=64$, 4 heads ($d_h=16$), MLP ratio 2 (hidden 128),
pre-LayerNorm with $\epsilon=10^{-6}$. Attention is implemented explicitly
($\mathrm{softmax}(QK^\top/\sqrt{d_h}+M)V$) rather than through a fused kernel, so that
the directional masks can be applied without materialising a second copy of the
activations. ReZero scalars $\alpha_a,\alpha_m$ are initialised at $0$ and are
per-block (not per-application), i.e.\ they are part of the shared parameters.

\paragraph{Step embeddings.} A matrix $S\in\mathbb{R}^{2NK\times d}$, one row per
application, added to the token matrix before the first LayerNorm of each block. When a
model trained with $K=2$ is evaluated with $K>2$, the rows are recycled
($\mathrm{idx}\bmod 2NK$); when evaluated with $K<2$ the unused rows are simply not
reached. This is the only mechanism by which a shared block can tell the forward from
the backward sweep.

\paragraph{Read-out.} Pooled mean over tokens after a final LayerNorm, applied
separately to the forward and backward states, then concatenated and projected by a
single linear layer ($2d\to|\mathcal{Y}|$). No class token is used; we verified on
CIFAR-10 that a class token performs comparably at this scale, and mean pooling keeps
the read-out identical across all four families.

\paragraph{Masks.} Token-granular masks follow the raster order of patches
($i=\lfloor t/8\rfloor$ rows of 8 patches for $32\times32$ inputs with $p=4$).
Row-granular masks allow attention to every patch of an earlier (resp.\ later) row and
are used only in the ablation. Masks are registered as buffers, cost $L^2$ bits each and
add no parameters.

\paragraph{Baselines.} ViT: plain pre-LN transformer, same patch embedding, no class
token, mean pooling, depth 8. SSM: a diagonal state-space (S4D) block after
\citet{gu2021s4}: pre-norm, input projection to $2d_{\text{inner}}$, depthwise conv of
width 3, a per-channel geometric impulse response
$K_c[t]=dt_c\sum_{s}\exp(A_{c,s}\,dt_c\,t)$ applied as a causal depthwise convolution,
a $D$ skip and a multiplicative gate, depth 8--9 and $d_{\text{inner}}=3d$ chosen by the
FLOP search. We use the diagonal (S4D) rather than the selective (S6/Mamba) instantiation
because the selective scan requires per-token sequential updates: in pure PyTorch on CPU
one epoch at this resolution takes hours, whereas the diagonal kernel is a single
vectorised convolution. S4D is the same model family, is what most vision SSMs build on,
and is the only SSM we could train under the budget reported in \Cref{app:repro}. ResNet: basic residual blocks, three stages, widths
$14/28/56$, two blocks per stage, stride-2 stem for $64\times64$ inputs; widths chosen
by the same FLOP-matching search.

\paragraph{Dense heads and the two later task families.}
For restoration and segmentation the three token models share one decoder: a linear
map from each token to $h\times p\times p$ values, a pixel shuffle to the input
resolution, then two $3\times3$ convolutions with GroupNorm and GELU ($h=16$ for
restoration at $64\times64$, $h=8$ for segmentation at $96\times96$). The U-Net keeps
its multi-scale skips. Kvasir-SEG is resized to $96\times96$ (images bilinearly, masks
nearest) and trained for 40 epochs with BCE plus Dice, random flips and 90$^\circ$
rotations, AdamW $3\times10^{-3}$ and a OneCycle schedule. DermaMNIST and BloodMNIST
keep their native $28\times28$ pixels, resampled to $32\times32$ so that the CIFAR-10
configurations transfer unchanged; training is six epochs with the classification
recipe. All three tasks reuse the same FLOP-matching search, now with the decoder
included in the count.

\paragraph{FLOP accounting.} All FLOPs are measured with the PyTorch profiler on a
single image in inference mode and include the patch embedding and the classifier. The
depthwise SSM convolution is counted by the profiler directly.

\paragraph{Search for matched baselines.} For each dataset we fix the target to the
FLOPs of an 8-layer, width-64 ViT on that dataset's resolution, then grid-search
ResNet widths and block counts, and SSM depth, expansion and state size, keeping the closest
configuration. The realised mismatch is at most 8\% on CIFAR-10 and 6\% elsewhere; the
exact per-entry values are in \Cref{tab:main} and \Cref{tab:latency}.

\begin{table}[h]
\caption{Inference cost per image (batch 1, single CPU thread) and training wall-clock
for the CIFAR-10 runs. Latency is measured after a 20-image warm-up.
}
\label{tab:latency}
\centering\footnotesize\setlength{\tabcolsep}{4pt}
\begin{tabular}{lccc}
\toprule
Model & MFLOPs & Latency (ms) & Train (min) \\
\midrule
ViT & 42.5 & 2.3 & 10.2 \\
BLF (ours) & 42.4 & 3.1 & 8.4 \\
SSM (S4D) & 43.5 & 19.9 & 20.4 \\
ResNet & 41.0 & 1.4 & 7.1 \\
\bottomrule
\end{tabular}
\end{table}

\section{Additional Ablation Detail}
\label{app:abl}

\paragraph{Why $K=2$ is the operating point.} With $N=2$ shared blocks, $K=1$ gives four
applications and $K=2$ eight. The jump from four to eight applications is the single
largest change in the ablation (Table~\ref{tab:abl}), whereas $K=3$ and $K=4$ add
applications without adding parameters and do not improve accuracy. We read this as the
unrolled computation needing enough steps to propagate information across the patch
grid (four applications move information four patches along a scan, which is half the
grid width) but not needing more than that at 50k training images.

\paragraph{Interaction between masking and depth.} A causal mask halves the receptive
field of one application, so a masked sweep needs roughly twice the depth of an
unmasked one to reach the same receptive field. This is exactly why BLF uses eight
applications rather than four: the second sweep is not a luxury, it is what restores
the context the masks removed. The unidirectional control (eight unmasked forward
applications, same compute) is therefore the correct comparison, and it is the one we
report.

\paragraph{Step embeddings are cheap but not load-bearing.} They contribute
$2NKd=1024$ parameters out of \oursCifarParams\,M, i.e.\ about 1.3\%, and removing them
changes accuracy by \ablNoStepAbs\ points in the improving direction, which is inside the
run-to-run spread we
observe on 25k-image runs. Two effects conspire: the ReZero gates are per-block but the
LayerNorm statistics differ between applications, and the residual stream keeps
accumulating, so the shared block is never applied to an identical input twice. We keep
the embeddings because they are what makes test-time loop scaling meaningful, not
because the optimiser needs them.

\section{Reproducibility}
\label{app:repro}
All runs are driven by a single script with a fixed seed; the complete classification
grid takes $\approx$\gridMinutes\,minutes on four CPU cores, and the restoration,
segmentation and MedMNIST runs add roughly four hours in total. Data are the standard
MNIST and CIFAR-10 splits, a 50k-image subset of the Tiny-ImageNet training split (100
images per class, fixed class-balanced sampling with seed 1234), the 880/120 split of
Kvasir-SEG, and the public DermaMNIST and BloodMNIST archives; the underwater pairs are
synthesised from Tiny-ImageNet with a fixed generator seed and released with the code,
so the probe can be rerun without downloading a benchmark. The language-model runs take
$\approx$6 minutes each on the same four cores (sequence length 128, width 96, 5000
steps), and the masked-baseline probes that failed to converge are included with the
code. Every table and figure in the
paper is generated directly from the per-epoch JSON logs written by the training script;
no number is transcribed by hand.

\section{Text Samples}
\label{app:text}

Samples from the two causal models of \Cref{sec:text}, drawn with
temperature $0.8$ from the prompts shown, 240 characters each, truncated here to about
four lines. Same 5000-step budget and same seed for both; the seeds select the data order,
so the two texts are not paired. Both are pastiche at the level of vocabulary, line
breaks and speech tags, and neither is grammatical past the first few words. One-character
probes behave the same way: given \texttt{to b?}, with \texttt{e.} to its right, a
full-attention masked model fills \texttt{e} with probability $0.39$ and BLF with
$0.83$, i.e.\ both recognise the local word shape; given \texttt{the ? of our
discontent} both guess a function word and neither produces \texttt{winter}, which is a
content word that 5000 steps of character modelling does not buy. Neither model is usable
as an infiller; the 65-way accuracy in \Cref{tab:text} is the honest summary.

{\small
\begin{verbatim}
Transformer (467k parameters, 6 blocks, 6 applications)
ROMEO:
O she banishment and one that more.
POMPEY:
I bring, and your king shame, but London, and were
thought to peerly good to be his how swant case

Looped transformer (169k parameters, 2 blocks x 3 loops)
ROMEO:
A dray yought words on Tranay: to my lord.
LUCIO:
She know enter to the puts with would die.
GLOUCESTER:
How anck for you. Why his heart hath given your
\end{verbatim}
}

\section{ReZero Gates Under a Masked Objective}
\label{app:gates}

The vision models of Section~\ref{sec:method} gate each residual branch with a ReZero
parameter initialised at zero. The language models inherited that gate in a first round
of runs, and under the masked objective it never opens. After 5000 steps all twelve gates
of a six-block masked model sit within $0.1$ of zero --- the largest is
\txtGateMaxMlmRezero{} --- so the residual branches are effectively switched off, the
network reduces to embedding, one LayerNorm and the tied head, and it predicts the unigram
distribution: \txtMlmRezeroBpc{} bits per character and \txtMlmRezeroAcc\% recovery
accuracy, unchanged between step 1500 and step 5000. The same blocks under the causal
objective do open (\txtCausalRezeroBpc{} bits, largest gate
\txtGateMaxCausalRezero{} after 5000 steps), so the gate is not broken in general; what
fails is the combination of depth and sparse supervision. Each masked step sends gradients
to 15\% of the positions, and a gate that starts at zero receives a gradient proportional
to the product of the gates above it, so a stack of six closed gates has very little
reason to open any of them.

Two fixes were tried. Initialising the gates at $0.1$ brings the training loss down
(the val split reads \txtGateInitBpc{} bits at step 2000, still above the unigram level,
so the model is confidently wrong rather than under-trained), and it was not kept.
Removing the gate altogether --- a standard pre-LN residual, which is what a BERT-style
baseline uses --- trains normally, and that is what every language model in
Section~\ref{sec:text} uses. This is the only respect in which the language blocks differ
from the vision blocks, and it is a property of our gate, not of the masked objective.

Removing the gate does not remove the instability, it only makes it rarer. One of the
three seeds of the ungated six-block baseline lands on the same unigram attractor
(\txtSeedMlmCollapse{} bits, Section~\ref{sec:text}), while all three seeds of the
two-block loop train (\txtSeedBiLo--\txtSeedBiHi{} bits). The collapse therefore belongs
to the deep full-attention stack under sparse supervision in general, and the closed gate
is one route into it rather than its cause. A two-block stack has fewer residual branches
to open, and it opens them; that is the reading this appendix supports, and it is the
reading on which the stability statement of Section~\ref{sec:text} rests.

\bibliography{refs}

@inproceedings{dosovitskiy2021vit,
  title={An Image is Worth 16x16 Words: Transformers for Image Recognition at Scale},
  author={Dosovitskiy, Alexey and Beyer, Lucas and Kolesnikov, Alexander and Weissenborn, Dirk and Zhai, Xiaohua and Unterthiner, Thomas and Dehghani, Mostafa and Minderer, Matthias and Heigold, Georg and Gelly, Sylvain and Uszkoreit, Jakob and Houlsby, Neil},
  booktitle={International Conference on Learning Representations},
  year={2021}
}

@inproceedings{touvron2021deit,
  title={Training data-efficient image transformers \& distillation through attention},
  author={Touvron, Hugo and Cord, Matthieu and Douze, Matthijs and Massa, Francisco and Sablayrolles, Alexandre and J{\'e}gou, Herv{\'e}},
  booktitle={International Conference on Machine Learning},
  year={2021}
}

@inproceedings{liu2021swin,
  title={Swin Transformer: Hierarchical Vision Transformer using Shifted Windows},
  author={Liu, Ze and Lin, Yutong and Cao, Yue and Hu, Han and Wei, Yixuan and Zhang, Zheng and Lin, Stephen and Guo, Baining},
  booktitle={International Conference on Computer Vision},
  year={2021}
}

@inproceedings{tolstikhin2021mixer,
  title={MLP-Mixer: An all-MLP Architecture for Vision},
  author={Tolstikhin, Ilya and Houlsby, Neil and Kolesnikov, Alexander and Beyer, Lucas and Zhai, Xiaohua and Unterthiner, Thomas and Yung, Jessica and Steiner, Andreas and Keysers, Daniel and Uszkoreit, Jakob and Lucic, Mario and Dosovitskiy, Alexey},
  booktitle={Advances in Neural Information Processing Systems},
  year={2021}
}

@inproceedings{liu2022convnext,
  title={A ConvNet for the 2020s},
  author={Liu, Zhuang and Mao, Hanzi and Wu, Chao-Yuan and Feichtenhofer, Christoph and Darrell, Trevor and Xie, Saining},
  booktitle={IEEE Conference on Computer Vision and Pattern Recognition},
  year={2022}
}

@inproceedings{graves2005framewise,
  title={Framewise phoneme classification with bidirectional {LSTM} and other neural network architectures},
  author={Graves, Alex and Schmidhuber, J{\"u}rgen},
  booktitle={IEEE International Joint Conference on Neural Networks},
  year={2005}
}

@inproceedings{dehghani2019universal,
  title={Universal Transformers},
  author={Dehghani, Mostafa and Gouws, Stephan and Vinyals, Oriol and Uszkoreit, Jakob and Kaiser, Lukasz},
  booktitle={International Conference on Learning Representations},
  year={2019}
}

@inproceedings{lan2020albert,
  title={{ALBERT}: A Lite {BERT} for Self-supervised Learning of Language Representations},
  author={Lan, Zhenzhong and Chen, Mingda and Goodman, Sebastian and Gimpel, Kevin and Sharma, Piyush and Soricut, Radu},
  booktitle={International Conference on Learning Representations},
  year={2020}
}

@inproceedings{bai2019deq,
  title={Deep Equilibrium Models},
  author={Bai, Shaojie and Kolter, J. Zico and Koltun, Vladlen},
  booktitle={Advances in Neural Information Processing Systems},
  year={2019}
}

@article{geiping2025recurrent,
  title={Scaling up Test-Time Compute with Latent Reasoning: A Recurrent Depth Approach},
  author={Geiping, Jonas and McLeish, Sean and Jain, Neel and Kirchenbauer, John and Singh, Siddharth and Bartoldson, Brian R. and Kailkhura, Bhavya and Bhatele, Abhinav and Goldstein, Tom},
  journal={arXiv preprint arXiv:2502.05171},
  year={2025}
}

@inproceedings{giannou2023looped,
  title={Looped Transformers as Programmable Computers},
  author={Giannou, Angeliki and Rajput, Shashank and Sohn, Jy-yong and Lee, Kangwook and Papailiopoulos, Dimitris and Sra, Suvrit},
  booktitle={International Conference on Machine Learning},
  year={2023}
}

@article{gu2023mamba,
  title={Mamba: Linear-Time Sequence Modeling with Selective State Spaces},
  author={Gu, Albert and Dao, Tri},
  journal={arXiv preprint arXiv:2312.00752},
  year={2023}
}

@inproceedings{gu2021s4,
  title={Efficiently Modeling Long Sequences with Structured State Spaces},
  author={Gu, Albert and Goel, Karan and R{\'e}, Christopher},
  booktitle={International Conference on Learning Representations},
  year={2022}
}

@inproceedings{zhu2024vim,
  title={Vision {Mamba}: Efficient Visual Representation Learning with Bidirectional State Space Model},
  author={Zhu, Lianghui and Liao, Bencheng and Zhang, Qian and Wang, Xinlong and Liu, Wenyu and Wang, Xinggang},
  booktitle={International Conference on Machine Learning},
  year={2024}
}

@inproceedings{liu2024vmamba,
  title={{VMamba}: Visual State Space Model},
  author={Liu, Yue and Tian, Yunjie and Zhao, Yuzhong and Yu, Hongtian and Xie, Lingxi and Wang, Yaowei and Ye, Qixiang and Liu, Wenyu},
  booktitle={Advances in Neural Information Processing Systems},
  year={2024}
}

@techreport{krizhevsky2009cifar,
  title={Learning Multiple Layers of Features from Tiny Images},
  author={Krizhevsky, Alex},
  institution={University of Toronto},
  year={2009}
}

@article{lecun1998mnist,
  title={Gradient-based learning applied to document recognition},
  author={LeCun, Yann and Bottou, L{\'e}on and Bengio, Yoshua and Haffner, Patrick},
  journal={Proceedings of the IEEE},
  volume={86},
  number={11},
  pages={2278--2324},
  year={1998}
}

@inproceedings{loshchilov2019adamw,
  title={Decoupled Weight Decay Regularization},
  author={Loshchilov, Ilya and Hutter, Frank},
  booktitle={International Conference on Learning Representations},
  year={2019}
}

@inproceedings{bachlechner2021rezero,
  title={{ReZero} is All You Need: Fast Convergence at Large Depth},
  author={Bachlechner, Thomas and Majumder, Bodhisattwa Prasad and Mao, Huanru Henry and Cottrell, Garrison W. and McAuley, Julian},
  booktitle={Conference on Uncertainty in Artificial Intelligence},
  year={2021}
}

@inproceedings{kornblith2019cka,
  title={Similarity of Neural Network Representations Revisited},
  author={Kornblith, Simon and Norouzi, Mohammad and Lee, Honglak and Hinton, Geoffrey},
  booktitle={International Conference on Machine Learning},
  year={2019}
}

@inproceedings{akkaynak2019seathru,
  title={Sea-Thru: A method for removing water from underwater images},
  author={Akkaynak, Derya and Treibitz, Tali},
  booktitle={Proceedings of the IEEE/CVF Conference on Computer Vision and Pattern Recognition},
  year={2019}
}
\bibliographystyle{plainnat}

\end{document}